\documentclass[letterpaper]{article} 
\usepackage{aaai2027}  
\usepackage[hyphens]{url}  
\usepackage{graphicx} 
\usepackage{natbib}  
\usepackage{caption} 
\usepackage{algorithm}
\usepackage{algorithmic}

\usepackage{newfloat}
\usepackage{listings}
\DeclareCaptionStyle{ruled}{labelfont=normalfont,labelsep=colon,strut=off} 
\floatstyle{ruled}
\newfloat{listing}{tb}{lst}{}
\floatname{listing}{Listing}

\usepackage{booktabs}

\usepackage{amsmath}
\DeclareMathOperator*{\argmax}{arg\,max}

\usepackage{array}
\newcolumntype{R}[1]{>{\raggedleft\arraybackslash}p{#1}}

\usepackage{tabularx}

\usepackage[x11names,dvipsnames]{xcolor}

\newcommand{\best}[1]{\textbf{#1}}
\newcommand{\second}[1]{\underline{#1}}

\usepackage{xcolor}
\usepackage{soul}
\sethlcolor{yellow}
\renewcommand{\hl}[1]{#1}

\title{ATLAS: Agentic Template-Centric Log Search for Interactive Root Cause Analysis}
\author {
    Sayantan Pal\textsuperscript{\rm 1}\thanks{Work done while interning at Nutanix.},
    Arpit Mittal\textsuperscript{\rm 1}\footnotemark[1],
    Hezhi Xie\textsuperscript{\rm 2}\footnotemark[1],
    Ayush Kumar\textsuperscript{\rm 3}\footnotemark[1],
    Sean Noh\textsuperscript{\rm 4}\footnotemark[1],
    Marina Kalicanin\textsuperscript{\rm 5},
    Rohini Srihari\textsuperscript{\rm 1},
    Pingjin Wen\textsuperscript{\rm 5},
    Debojyoti Dutta\textsuperscript{\rm 5},
    Ganesh Ramesh\textsuperscript{\rm 5},
    Geetha Srikantan\textsuperscript{\rm 5}
}
\affiliations {
    \textsuperscript{\rm 1}University at Buffalo\\
    \textsuperscript{\rm 2}University of California, Davis\\
    \textsuperscript{\rm 3}Carnegie Mellon University\\
    \textsuperscript{\rm 4}Dartmouth College\\
    \textsuperscript{\rm 5}Nutanix\\
}

\begin{document}

\maketitle

\begin{abstract}
System logs provide critical observability into modern software environments, yet extracting actionable insights is increasingly impeded by the rigidity of standard retrieval methods. Engineers are currently forced to rely on keyword-driven searches that lack semantic flexibility, making debugging workflows vulnerable to log evolution and ineffective when diagnosing unprecedented failure modes. We present \textbf{ATLAS}, an agentic, template-centric log search framework that treats log templates rather than raw log lines as the fundamental retrieval unit. ATLAS combines compact embedding models
with hybrid retrieval strategies like query reformulation, lexical reranking, and introduces \textbf{LogEmbed}, a log-specific contrastive encoder, to bridge the semantic gap between natural language queries and structured log templates. We introduce \textbf{TEMPLAR}, a public benchmark for template-level log retrieval. ATLAS delivers significant gains over strong baselines, with Natural Language queries
improving from negligible to MRR $\mathbf{= 0.38}$. In industrial deployment, ATLAS reduces investigation cycles from weeks to days while achieving \textbf{98\%} log compression with full semantic searchability.
\end{abstract}


\section{Introduction}

\begin{figure}[htbp]
    \centering
    \includegraphics[width=1.0\columnwidth]{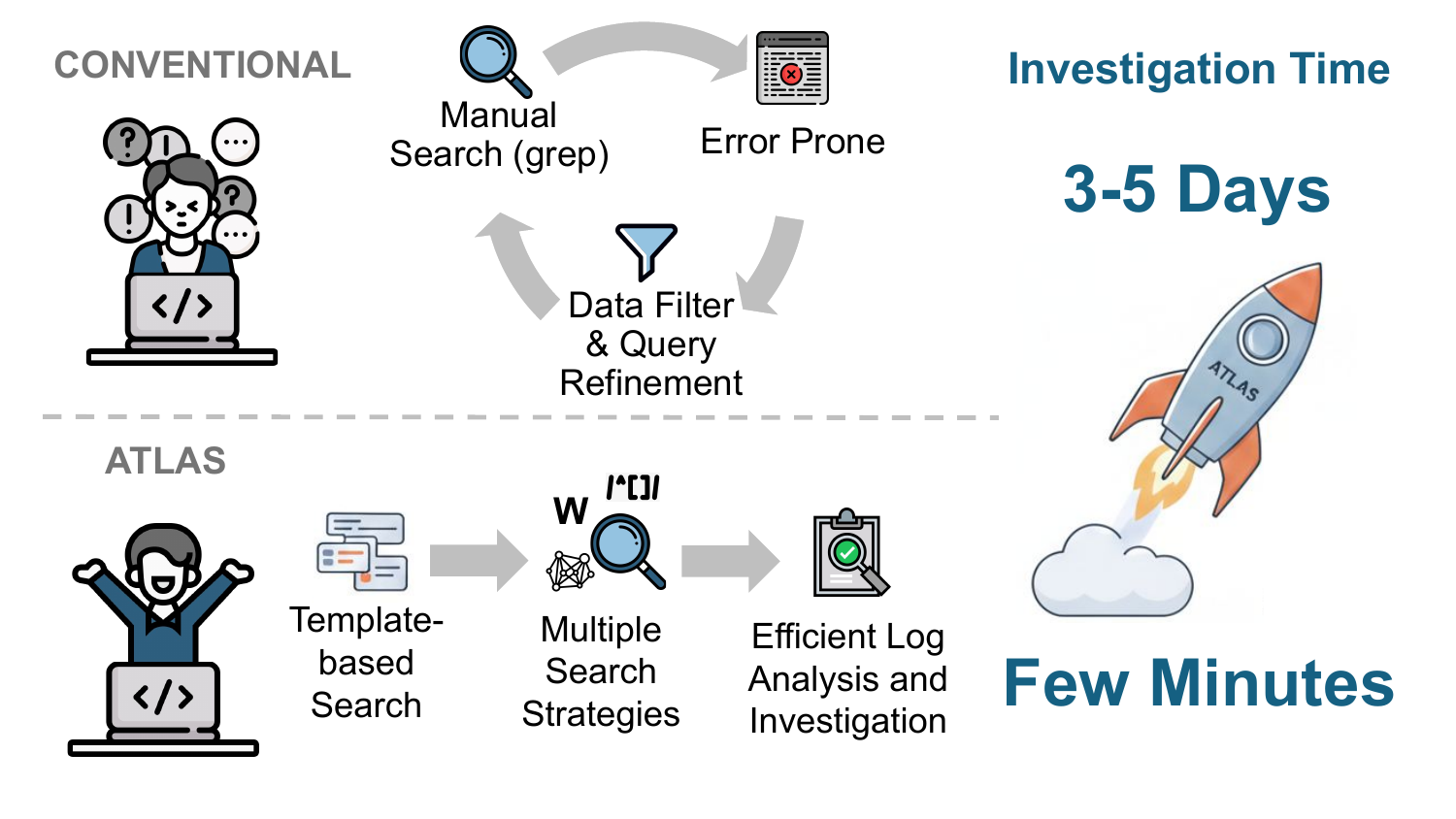}
    \caption{
Comparison between conventional keyword-based log search and \textbf{ATLAS}. While manual grep-driven workflows require iterative refinement and days of investigation, ATLAS enables template-centric, agentic retrieval that reduces the time for agentic retrieval to minutes.
}
    \label{fig:intro}
\end{figure}


Modern large-scale software systems continuously generate system logs \cite{sabato2007analyzing} that record execution traces \cite{zhou2019latent}, configuration changes, warnings, and error states across distributed components \cite{lin1990error}. In enterprise cloud and infrastructure platforms, these logs serve as the primary forensic signal for understanding system behavior, diagnosing failures, and validating software correctness during testing and deployment \cite{10.1145/3338906.3338931, 10.1109/ICSE48619.2023.00204, 10466820, huang-etal-2025-logrules, wang-etal-2025-towards-multi}. The growing scale and complexity of modern systems, along with the resulting explosion in log volume (hundreds of terabytes per day in production environments \cite{bajpai-etal-2025-hg}), are exposing new bottlenecks in extracting failure-relevant information for efficient and timely root cause analysis \hl{(RCA)} and resolution \cite{zhang2025failure, 10.1109/ICSE43902.2021.00130, chen2023automaticrootcauseanalysis, huang-etal-2025-logrules, soldani2022anomaly}.

In practice, Quality Assurance (QA) and reliability engineers rely heavily on manual and rule-based log search techniques, often using keyword-based tools such as \texttt{grep}\footnote{\url{https://www.gnu.org/software/grep/}}, to locate failure-relevant evidence during RCA \cite{ijcai2019p658, 9534113}. Finding precise results requires multiple domain-expert-led search cycles that rely on exact or near-exact lexical matching, making them brittle to surface-level variation \cite{9209707, 9534113, 10.1109/ASE51524.2021.9678773, chen2023automaticrootcauseanalysis, 10.1109/ICSE55347.2025.00234, software4040029}. In complex distributed systems, this process often requires engineers to examine logs from adjacent or less familiar services beyond their primary domain, further increasing the cognitive burden on engineers as logs evolve and error messages drift over time \cite{7476654, 10.1145/3338906.3338931, cândido2021logbasedsoftwaremonitoringsystematic, wang2025crosssystemsoftwarelogbasedanomaly}.


Prior research \cite{10.1007/978-3-319-25255-1_69, Chen2022, 10.1145/3769820, 10.1145/3133956.3134015, 9338283, 10.1109/ASE51524.2021.9678773, almodovar-etal-2022-language, 10466820, 9209707, 10771346} has improved retrieval efficiency in controlled settings. However, it often operates at the level of raw log lines or individual tokens, treating logs as unstructured text rather than canonical representations of system events. This design leads to high storage and computational overhead, limited interpretability, or reduced robustness under log evolution \cite{8952406, 10.1145/3338906.3338931, cheng2023logailibraryloganalytics}. State-of-the-art (SOTA) offline log analysis methods are at variance with the practical requirements of engineers who need fast, explainable, and adaptive log search in continuously changing systems \cite{10.1145/3540250.3558963}.

The above mentioned challenges reveal a fundamental limitation in existing log search systems: \textit{treating individual log lines as the primary retrieval unit leads to redundant indexing, brittle matching, and poor generalization as logs evolve}. To bridge the gap between industrial practice and existing log analysis methods, effective log search must operate over a stable abstraction of system behavior rather than raw log lines. Motivated by this observation, we rethink log search around log templates as the primary retrieval abstraction and design an agentic retrieval pipeline that adapts to different query regimes encountered during RCA (Figure \ref{fig:intro}).

Our contributions include: \textbf{(1)} \textbf{ATLAS}
(\textbf{A}gentic \textbf{T}emplate-centric \textbf{L}og
\textbf{A}daptive \textbf{S}earch), an agentic retrieval framework
for interactive RCA; \textbf{(2)} \textbf{LogEmbed}, a log-specific
contrastive encoder; \textbf{(3)}
\textbf{TEMPLAR} (\textbf{TEMP}late \textbf{L}og \textbf{A}nalysis
and \textbf{R}etrieval), a public benchmark for evaluating
template-level log retrieval; and \textbf{(4)} an extensive empirical
study on both public and internal production logs, demonstrating the
utility of ATLAS for industrial RCA.

\section{Literature Review}

\subsection{Log Indexing \& Retrieval Techniques}

\paragraph{Log Indexing.}
Efficient log search relies on indexing structures for scalable querying. While structured logs can leverage traditional database indices such as hash, bitmap, and B+-trees for equality and range queries~\cite{10.1007/978-3-319-25255-1_69, Chen2022, kvetmichal}, production logs are typically semi-structured or free-form text, making inverted indices the dominant strategy for keyword-based retrieval~\cite{10.1145/1132956.1132959}. Systems such as LogCloud~\cite{10.14778/3742728.3742733} and REI~\cite{10.1145/3769820} further enhance inverted indexing with compression-aware and n-gram techniques to support substring and regular-expression queries at scale. However, these approaches continue to treat raw log lines as independent indexable units.

\paragraph{Log Retrieval.}
Recent work has explored embedding-based semantic retrieval for logs~\cite{9209707, 10771346}, encoding log lines into dense vectors and retrieving them via nearest-neighbor search. Modern Information Retrieval (IR) systems combine sparse lexical scoring like BM25~\cite{10.1561/1500000019} with dense bi-encoder retrievers~\cite{karpukhin-etal-2020-dense, 10.1145/3397271.3401075, 10.1145/3404835.3463098, pipitone2025zeloeloinspiredtrainingmethod} to balance keyword precision and semantic intent. However, existing log retrieval approaches primarily treat raw log lines as the retrieval unit, lacking support for iterative, engineer-in-the-loop RCA workflows. Consequently, the interplay between retrieval abstraction (raw lines versus templates), indexing strategy, and hybrid scoring remains underexplored for system logs.


\subsection{Existing Log Search Systems}
Industrial platforms like Splunk\footnote{\url{https://www.splunk.com/}} and
Elasticsearch\footnote{\url{https://www.elastic.co/}} use inverted indices for
keyword retrieval over raw log lines \cite{zhu2023loghub, sabato2007analyzing,
10.1145/3338906.3338931}, limiting the quality to string-level overlap
\cite{10.1109/ICSE43902.2021.00130}. This causes brittleness to vocabulary
mismatch \cite{huang-etal-2025-logrules, 10771346} and semantic drift across
software versions \cite{7476654, wang2025crosssystemsoftwarelogbasedanomaly}.
Recent work on compressed log representations \cite{li2024logshrink, 298772,
273737, 10.1145/3769820} improves storage efficiency but still operates over
raw log lines, leaving interactive RCA's semantic complexity unaddressed
\cite{chen2023automaticrootcauseanalysis, zhang2025failure}.

\textit{These aforementioned challenges motivate us to explore this underexplored design space by rethinking log retrieval around template-level abstractions and adaptive, hybrid retrieval mechanisms tailored for interactive RCA.}

\section{Data Curation}

We introduce \textbf{TEMPLAR}, a template-centric retrieval dataset built from LogHub 2.0~\cite{zhu2023loghub} and extended with structurally complex, longer templates from RCAEval (RE3-TT)~\cite{10.1145/3701716.3715290}. 
As internal logs are proprietary, \textbf{TEMPLAR\_Corpus} approximates industrial noise and lexical variability for reproducibility.

\subsection{Data Parsing}
LogHub 2.0~\cite{zhu2023loghub} covers logs from 15 heterogeneous services; we extract unique \texttt{EventId}–\texttt{EventTemplate} pairs from its structured files. For RCAEval (RE3-TT)~\cite{10.1145/3701716.3715290}, which lacks templates, we apply Drain3~\cite{8029742} to raw logs and extract longer, structurally richer templates as a controlled hard subset. In total, we obtain 3,488 LogHub templates and 499 RCAEval templates.

\subsection{Data Augmentation \& Filtration}
Each canonical template is augmented with
structure-preserving synthetic variants via GPT-4o
(Appendix A.1)
: seven per LogHub template
(retaining top-5 by MiniLM\footnote{\texttt{sentence-transformers/all-MiniLM-L6-v2}}
cosine similarity) and five per RCAEval template (retaining top-4),
expanding 3,488 and 499 bases to 20,848 and 2,495 templates
respectively, \hl{yielding \textbf{TEMPLAR\_Corpus} with} a total of 23,343 \hl{templates} (Algorithm 2, 
Appendix D).


\subsection{TEMPLAR\_Bench Construction}
\textbf{TEMPLAR\_Bench} is constructed from \textbf{TEMPLAR\_Corpus}
(\hl{Appendix A.3}). Each entry contains the gold
canonical template (\texttt{EventTemplate} with
\texttt{EventId}\footnote{Terminology from LogHub.}), an aligned log
line $\mathbf{q}^{LL}$, and a natural-language query $\mathbf{q}^{NL}$ generated
by GPT-4o\footnote{Internal log queries were annotated by a dedicated
team.} from $\mathbf{q}^{LL}$, plus source and occurrence metadata. The
RCAEval extension randomly selects 100 template--log-line pairs from
the 499 parsed templates to form a harder split with longer,
structurally richer templates.


\subsection{Contrastive Data Construction}
We construct supervised contrastive pairs $(\mathbf{q}^{LL}, T)$ and
$(\mathbf{q}^{NL}, T)$ from the LogHub portion of \textbf{TEMPLAR}, using
only the canonical template $T$ as the positive target. Data is split
at the event level to prevent leakage, with hard negatives mined from
synthetic variants, same-source templates, and lexically similar
events. Split statistics, negative composition, and qualitative
examples are in Appendix B.1 
and Appendix B.2. 

\begin{figure*}[htbp]
    \centering
    \includegraphics[width=0.90\textwidth]{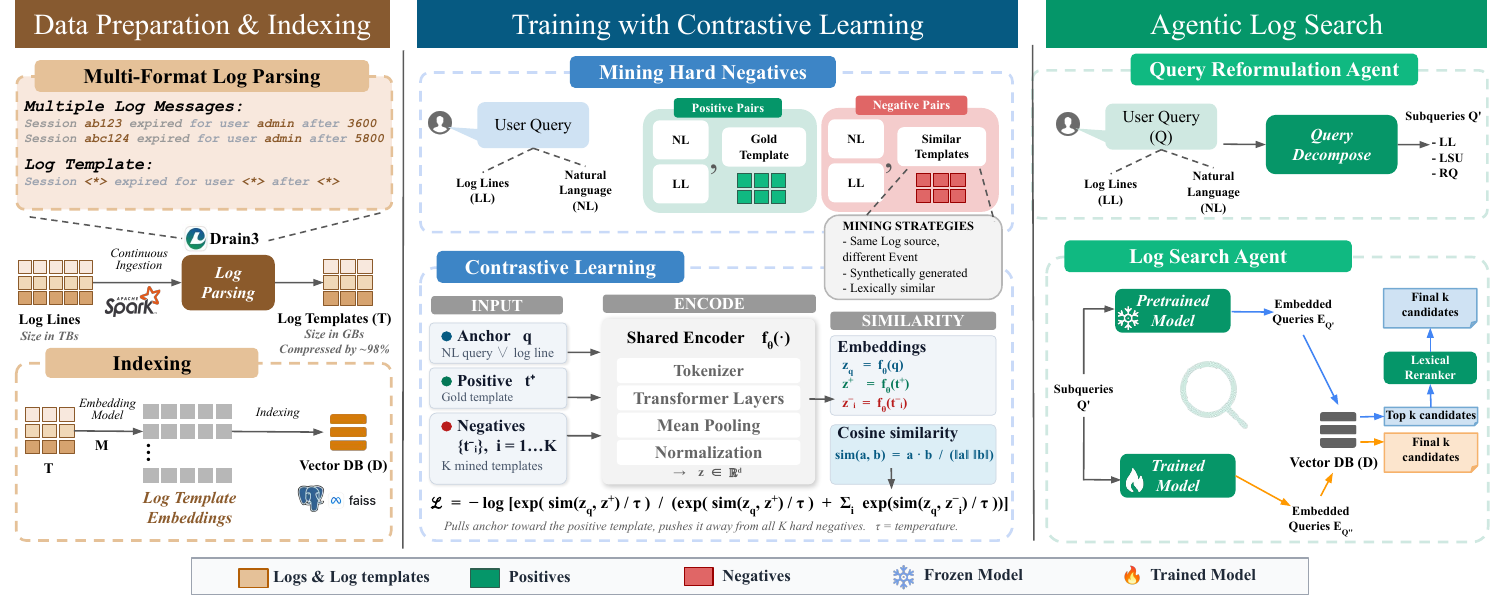}
    \caption{Overview of the \textbf{ATLAS} framework. Logs are parsed into canonical templates, embedded, and indexed in a vector database. ATLAS further trains a log-specific embedding model using contrastive learning, pulling log-line and natural-language queries closer to their canonical templates while pushing them away from synthetic, same-source, lexically similar hard negatives. During search, an agentic pipeline generates complementary subqueries and retrieves templates using both pretrained and contrastively trained models, followed by lexical reranking to return the final top-$k$ candidates.}
    \label{fig:main}
\end{figure*}

\section{Methodology}

To address the aforementioned challenges, we propose a unified framework called 
\textbf{ATLAS} (\textbf{A}gentic \textbf{T}emplate \textbf{L}og \textbf{A}daptive \textbf{S}earch). The overview of the ATLAS framework is shown in Figure~\ref{fig:main}, which formalizes log retrieval within a unified representation space and adapts retrieval strategies based on query characteristics encountered during interactive RCA.

\subsection{Problem Setup \& Terminology}




\noindent\textbf{Log Contrastive Unit (LCU)}~\cite{10.1145/3729377}.
A set of log messages that share common structural patterns while differing in parameter values, enabling contrastive analysis of invariant and variable components.

\noindent\textbf{Log Static Unit (LSU)} (ours). 
Given an LCU, we define the \emph{Log Static Unit} as the invariant structural component shared across logs, representing the canonical system log semantics independent of variable parameters.

We consider a template index $\mathcal{T} = \{T_i\}_{i=1}^{N}$. During interactive RCA, engineers may issue queries in two forms: (i) a raw log line query $\mathbf{q}^{LL}$ or (ii) a natural language query $\mathbf{q}^{NL}$ describing system behavior (See Appendix A.5 
for Qualitative Examples). We denote a query as $\mathbf{q} \in \mathcal{Q}$, where $\mathcal{Q} = \mathcal{Q}^{LL} \cup \mathcal{Q}^{NL}$. Given a query $\mathbf{q}$, the retrieval task is to identify the most relevant template
$
T^* = \argmax_{T_i \in \mathcal{T}} f(\mathbf{q}, T_i),
$
where $f(\cdot)$ denotes a relevance scoring function defined over heterogeneous query representations.

\textbf{Challenges.} This retrieval problem is challenging for several reasons. \textit{First, system logs are semi-structured and contain high lexical variability, including out-of-vocabulary (OOV) tokens, which limits the effectiveness of purely lexical matching. Second, while raw log-line queries often share surface-level tokens with stored templates, natural language queries require semantic interpretation and abstraction of system behavior. Lightweight embedding models with limited capacity frequently struggle to bridge this semantic gap, while lexical methods fail when vocabulary mismatches occur.}

\subsection{Problem Reformulation}

We reformulate template retrieval as an adaptive, agentic search problem over a continuously evolving template index. Let $\mathcal{T}=\{T_i\}_{i=1}^{N}$ denote the set of canonical templates. Each template is embedded into a shared representation space using an embedding function $\phi(\cdot)$, and indexed in a vector database as
$
\mathcal{I}=\{(\phi(T_i), T_i)\}_{i=1}^{N}.
$
To maintain freshness under production settings, ATLAS employs a \emph{continuous indexing agent} that monitors incoming logs through an Apache Spark\footnote{https://spark.apache.org/} based ingestion pipeline and periodically updates $\mathcal{I}$ by incorporating newly discovered templates.

At query time, a central \emph{orchestrator agent} receives a query $\mathbf{q} \in \mathcal{Q}$ and first determines its type
$
\hat{y}=\argmax_{y\in\{LL,NL\}} p(y\mid \mathbf{q}),
$
using a fine-tuned classifier.\footnote{\texttt{facebook/bart-large-mnli}} Based on $\hat{y}$, the query is routed to specialized retrieval agent.

\subsubsection{Contrastive Template Encoder.}
\label{sec:contrastive_encoder}

To improve robustness under noisy template indexes, we further train
the embedding function $\phi(\cdot)$ using supervised contrastive
learning to train LogEmbed. For each event, we construct two positive query--template
pairs, $(\mathbf{q}^{LL}, T)$ and $(\mathbf{q}^{NL}, T)$, where $T$ is the
canonical template. Hard negatives are mined from (i) synthetic
variants of the same event, (ii) templates from the same source but
different events, (iii) lexically similar templates, and (iv) random
templates from other events. The encoder is trained with a
multi-negative InfoNCE objective:
\begin{equation}
\mathcal{L}_{\text{CL}} = -\log
\frac{
  e^{\operatorname{sim}(\mathbf{q},\,T^{+})/\tau}
}{
  e^{\operatorname{sim}(\mathbf{q},\,T^{+})/\tau}
  + \displaystyle\sum_{i=1}^{K}
    e^{\operatorname{sim}(\mathbf{q},\,T_i^{-})/\tau}
}
\label{eq:contrastive_loss}
\end{equation}
where $T^{+}$ is the canonical template,
$\{T_i^{-}\}_{i=1}^{K}$ are mined negatives, and $\tau$ is the
temperature. This objective pulls each query toward its gold template
while pushing it away from confusing distractors. Details of the data
construction and training hyperparameters are in
Appendix B.1 
and B.3. 

\subsubsection{LL Retrieval Agent ($\mathcal{A}_{LL}$).}

For raw log queries $\mathbf{q}^{LL}$, lexical overlap with stored templates is typically strong. The agent embeds the query using the same encoder,
$
\mathbf{z}_q=\phi(\mathbf{q}^{LL}),
$
and retrieves candidate templates via nearest-neighbor search.
\[
\mathcal{C}_k=\text{Top-}k_{T_i \in \mathcal{T}} \ \text{sim}(\mathbf{z}_q,\phi(T_i)).
\]
To further exploit surface-form similarity, the retrieved candidates are refined using a lexical reranking function $g(\mathbf{q}^{LL},T_i)$ applied over the candidate set. The final prediction is
$
T^*=\argmax_{T_i \in \mathcal{C}_k} g(\mathbf{q}^{LL},T_i).
$

\subsubsection{NL Retrieval Agent ($\mathcal{A}_{NL}$).}
Natural language queries $\mathbf{q}^{NL}$ exhibit weak lexical alignment
with log templates and require semantic reformulation before retrieval.
A lightweight LLM\footnote{\texttt{microsoft/Phi-4-mini-instruct}}
extracts LSU-like structural semantics from the input query, producing
$\mathbf{q}^{LSU}=\psi(\mathbf{q}^{NL})$. A domain mapping
$\mathcal{M}:\mathcal{Q}^{LSU}\rightarrow\mathcal{T}^{LSU}$ projects
these to canonical template-level LSUs. Given $\mathbf{q}^{NL}$,
$\mathbf{q}^{LSU}$, and $\mathcal{M}$, ATLAS performs agentic query
reformulation
$
\tilde{\mathbf{q}}=\rho(\mathbf{q}^{NL},\mathbf{q}^{LSU},\mathcal{M})
$
via a multi-agent LLM council,\footnote{\url{https://github.com/karpathy/llm-council}}
where reviewer models generate candidate reformulations and a chairman
model selects the final query for retrieval,
$
T^*=\argmax_{T_i\in\mathcal{T}} f(\tilde{\mathbf{q}}^*,T_i).
$
Detailed agent interactions are provided in Appendix C.

\section{Experiments}

We evaluate multiple compact embedding models for template indexing and query encoding across two settings: \textbf{TEMPLAR} and \textbf{Internal Logs}, comparing a pretrained (\textbf{Pre}) configuration against a contrastively fine-tuned (\textbf{CL}) variant. To prevent data leakage, CL evaluations use a decontaminated subset of TEMPLAR (626 pairs) with test events held out from training, rather than the full benchmark ($\sim$1,500 pairs). We further compare against two strong retrieval baselines: \textbf{ColBERTv2}~\cite{santhanam-etal-2022-colbertv2},
a late-interaction dense retriever, and \textbf{SC-MAR} \footnote{\url{https://github.com/NVIDIA/GenerativeAIExamples/tree/main/community/log_analysis_multi_agent_rag}}, a
self-corrective multi-agent RAG system using the Nemotron model. For training-free configurations, \textbf{LL queries} use BM25 lexical reranking over dense top-$k$ candidates, and \textbf{NL queries} use the agentic query reformulation pipeline. Performance is evaluated using standard IR metrics (H@1, MRR, AP) and NLP metrics (BLEU,
ROUGE-L, BERTScore-F1). Detailed model configurations, database setups, and evaluation metrics are in Appendix E.

\section{Results \& Discussion}

\begin{table*}[htbp]
    \centering
    \small
    \setlength{\tabcolsep}{2.8pt}
    \renewcommand{\arraystretch}{1.10}

    \begin{tabular}{@{}ll*{9}{c}@{}}
    \toprule
    \textbf{Query} &
    \textbf{Model} &
    \multicolumn{3}{c}{\textbf{H@1}} &
    \multicolumn{3}{c}{\textbf{MRR}} &
    \multicolumn{3}{c}{\textbf{AP}} \\
    \cmidrule(lr){3-5}
    \cmidrule(lr){6-8}
    \cmidrule(lr){9-11}
    & &
    \textbf{Pre} & \textbf{CL} & \textbf{$\Delta$} &
    \textbf{Pre} & \textbf{CL} & \textbf{$\Delta$} &
    \textbf{Pre} & \textbf{CL} & \textbf{$\Delta$} \\

    \midrule
    \multicolumn{11}{l}{
        \textbf{TEMPLAR}
        \textit{(23,343 templates indexed; 626 benchmark pairs)}
    } \\
    \midrule

    \textbf{LL}
       & Gemma
       & 0.8051 & 0.9888 & \textbf{+0.184}
       & 0.8697 & 0.9931 & +0.123
       & 0.8708 & 0.9933 & +0.123 \\

    & MiniLM
       & 0.8498 & 0.9808 & +0.131
       & 0.8869 & 0.9886 & +0.102
       & 0.8871 & 0.9886 & +0.102 \\

    & Nomic
       & \textbf{0.9185} & \textbf{0.9920} & +0.074
       & \textbf{0.9468} & \textbf{0.9952} & +0.048
       & 0.9470 & \textbf{0.9952} & +0.048 \\

    & Qwen
       & 0.8147 & 0.9904 & +0.176
       & 0.8625 & 0.9924 & \textbf{+0.130}
       & 0.8621 & 0.9924 & \textbf{+0.130} \\

    \addlinespace[3pt]

    \textbf{NL}
       & Gemma
       & 0.2061 & \textbf{0.4888} & \textbf{+0.283}
       & \textbf{0.3829} & \textbf{0.6102} & \textbf{+0.227}
       & \textbf{0.3847} & \textbf{0.6125} & +0.228 \\

    & MiniLM
       & \textbf{0.2173} & 0.3994 & +0.182
       & 0.3696 & 0.5744 & +0.205
       & 0.3715 & 0.5768 & +0.205 \\

    & Nomic
       & 0.2157 & 0.4457 & +0.230
       & 0.3782 & 0.5853 & +0.207
       & 0.3806 & 0.5875 & +0.207 \\

    & Qwen
       & 0.1629 & 0.4169 & +0.254
       & 0.3430 & 0.5830 & \textbf{+0.240}
       & 0.3449 & 0.5850 & \textbf{+0.240} \\

    \addlinespace[3pt]

    \textbf{RQ}
       & Gemma
       & 0.2748 & \textbf{0.5335} & \textbf{+0.259}
       & \textbf{0.4395} & \textbf{0.6378} & \textbf{+0.198}
       & \textbf{0.4412} & \textbf{0.6398} & \textbf{+0.199} \\

    & MiniLM
       & 0.2859 & 0.4728 & +0.187
       & 0.4234 & 0.6160 & +0.193
       & 0.4253 & 0.6183 & +0.193 \\

    & Nomic
       & \textbf{0.2891} & 0.4872 & +0.198
       & 0.4323 & 0.6105 & +0.178
       & 0.4348 & 0.6121 & +0.177 \\

    & Qwen
       & 0.2524 & 0.4649 & +0.213
       & 0.4126 & 0.6070 & +0.194
       & 0.4143 & 0.6083 & +0.194 \\

    \midrule
    \multicolumn{11}{l}{
        \textbf{Internal Logs (Subset)}
        \textit{(24,960 templates indexed; 2,496 benchmark pairs)}
    } \\
    \midrule

    \textbf{LL}
       & Gemma
       & \textbf{0.0994} & 0.4026 & +0.303
       & \textbf{0.1366} & 0.4916 & +0.355
       & \textbf{0.1366} & 0.4916 & +0.355 \\

    & Nomic
       & 0.0661 & \textbf{0.4748} & \textbf{+0.409}
       & 0.1058 & \textbf{0.5648} & \textbf{+0.459}
       & 0.1058 & \textbf{0.5648} & \textbf{+0.459} \\

    \addlinespace[3pt]

    \textbf{NL}
       & Gemma
       & \textbf{0.0272} & \textbf{0.2881} & \textbf{+0.261}
       & \textbf{0.0536} & \textbf{0.3814} & +0.328
       & \textbf{0.0536} & \textbf{0.3814} & +0.328 \\

    & Nomic
       & 0.0024 & 0.2608 & +0.258
       & 0.0096 & 0.3460 & \textbf{+0.336}
       & 0.0096 & 0.3460 & \textbf{+0.336} \\

    \bottomrule
    \end{tabular}

    \caption{IR retrieval performance of pretrained (\textbf{Pre}) versus
    contrastively fine-tuned (\textbf{CL}) embedding models across query types:
    log-line (\textbf{LL}), natural language (\textbf{NL}), and reformulated query
    (\textbf{RQ}). Metrics are Hit@1 (H@1), Mean Reciprocal Rank (MRR), and Average
    Precision (AP); higher is better for all. $\Delta$ denotes the absolute gain of
    CL over Pre. \textbf{TEMPLAR} uses the full 23,343-template corpus with 626
    benchmark pairs. \textbf{Internal Logs} indexes $\sim$25k production templates
    against $\sim$2.5k engineer-annotated benchmark pairs. \textbf{IR Match Ratio is set to 1.0 (exact match)}. CL models are fine-tuned
    with the InfoNCE objective described in \S\ref{sec:contrastive_encoder};
    pretrained models use the same backbones without fine-tuning.}
    \label{tab:cl_ir_results}
\end{table*}

\begin{figure*}[htbp]
    \centering
    \includegraphics[width=0.90\textwidth]{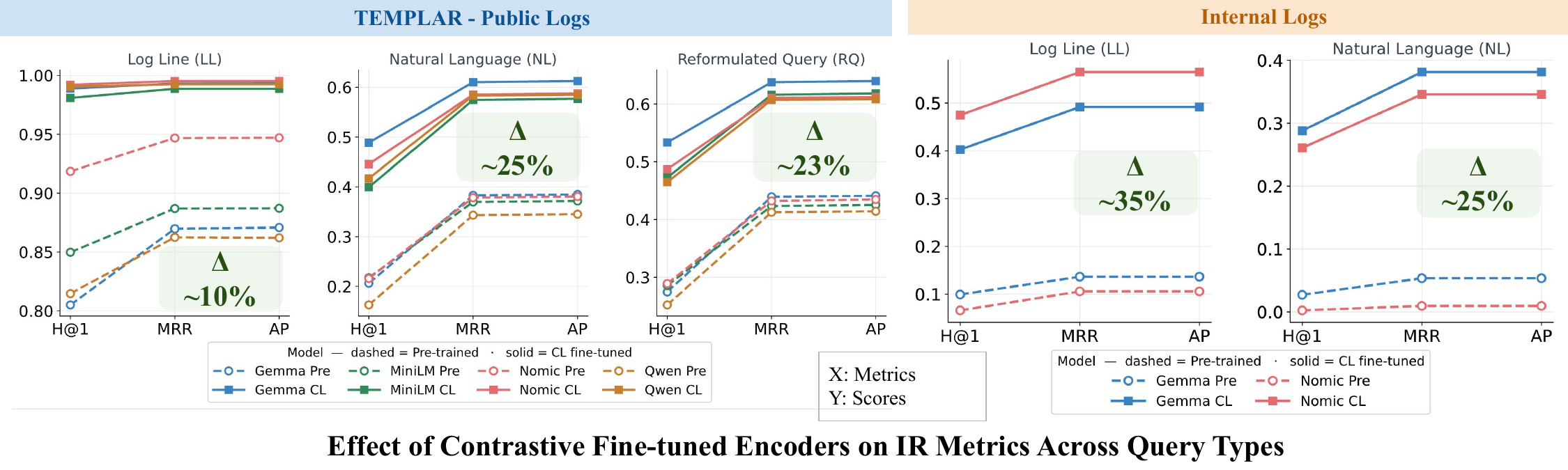}
    \caption{IR retrieval performance (Hit@1, MRR, AP) of pretrained (\textbf{Pre},
    dashed) vs.\ contrastively fine-tuned (\textbf{CL}, solid) embedding models across
    query types on \textbf{TEMPLAR} (three left panels) and \textbf{Internal Logs} (two
    right panels). CL fine-tuning yields consistent gains across all models and query
    types, with the largest improvements on NL queries where pretrained representations
    are weakest.}
    \label{fig:ir_results}
\end{figure*}

\begin{table}[t]
\centering
\small
\setlength{\tabcolsep}{3.8pt}
\renewcommand{\arraystretch}{1.15}

\begin{tabular}{l l ccc}
\toprule
\textbf{Query} & \textbf{Method} &
\textbf{H@1} & \textbf{MRR} & \textbf{AP} \\
\midrule

\multicolumn{5}{l}{\textit{Log Line (LL)}} \\
& ColBERTv2                & 0.7652 & 0.7981 & 0.7987 \\
& SC-MAR                   & 0.4649 & 0.6185 & 0.6185 \\
\cmidrule(lr){2-5}
& Gemma\textsubscript{Pre} & 0.8051 & 0.8697 & 0.8708 \\
& Nomic\textsubscript{Pre} & 0.9185 & 0.9468 & 0.9470 \\
\cmidrule(lr){2-5}
& Gemma\textsubscript{CL}  & 0.9888 & 0.9931 & 0.9933 \\
& \textbf{Nomic\textsubscript{CL}}
                           & \textbf{0.9920}
                           & \textbf{0.9952}
                           & \textbf{0.9952} \\

\midrule

\multicolumn{5}{l}{\textit{Reformulated Query (RQ)}} \\
& ColBERTv2                & 0.1645 & 0.2763 & 0.2779 \\
& SC-MAR                   & 0.1534 & 0.2902 & 0.2902 \\
\cmidrule(lr){2-5}
& Gemma\textsubscript{Pre} & 0.2748 & 0.4395 & 0.4412 \\
& Nomic\textsubscript{Pre} & 0.2891 & 0.4323 & 0.4348 \\
\cmidrule(lr){2-5}
& \textbf{Gemma\textsubscript{CL}}
                           & \textbf{0.5335}
                           & \textbf{0.6378}
                           & \textbf{0.6398} \\
& Nomic\textsubscript{CL}  & 0.4872 & 0.6105 & 0.6121 \\

\bottomrule
\end{tabular}

\caption{IR retrieval comparison on \textbf{TEMPLAR} against
ColBERTv2 and SC-MAR. Pretrained (\textbf{Pre}) and contrastively
fine-tuned (\textbf{CL}) variants of Gemma and Nomic are shown.
\textbf{Bold} denotes best per query type. CL models outperform
all baselines across every query regime.}
\label{tab:cl_comparison}
\end{table}
    

\noindent\textbf{IR Automated Metrics Results.}
Table~\ref{tab:cl_ir_results} and Figure~\ref{fig:ir_results} report
IR retrieval performance across both evaluation settings. CL
fine-tuning yields consistent gains on every model, query type, and
metric, with the largest improvements on NL queries where pretrained
models score near chance on Internal Logs (H@1 $<$ 0.03) yet CL
raises MRR to $0.35$--$0.38$. The necessity of CL fine-tuning is
further evident from Table~\ref{tab:cl_comparison}, where pretrained
models and strong retrieval baselines such as ColBERTv2 and SC-MAR
are substantially outperformed by our CL models across all query
types. Detailed per-model breakdowns are provided in
Appendix F.2.

\noindent\textbf{NLP Automated Metrics Results.}
CL models
achieve near-perfect NLP scores on LL queries (\textbf{Nomic}
BERTScore $= 0.999$), with the largest gains on NL queries where
contrastive fine-tuning closes the structural precision gap that
general-purpose encoders cannot bridge. Full breakdowns are in
Appendix F.2. 

\paragraph{Discussion.}
CL fine-tuning benefits semantically
demanding queries: NL and RQ queries gain $+0.21$--$+0.29$ H@1
versus $+0.07$--$+0.18$ for LL, where lexical overlap already aids
pretrained models. \textbf{Nomic} and \textbf{Gemma} achieve the
strongest absolute CL performance while \textbf{Qwen} shows the
largest relative gains, consistent across both benchmarks and 
confirming that the contrastive objective generalizes beyond its
training distribution. 

\hl{Beyond CL fine-tuning, query reformulation provides complementary gains by bridging the semantic gap between NL queries and structured log templates. However, on the RCAEval-derived TEMPLAR Hard split, long, structurally variable templates with repetitive OOV tokens complicate LSU extraction, limiting reformulation gains (Table 17, Appendix G).}

\hl{After retrieval, BM25 reranking effectively exploits lexical overlap for LL queries, yielding consistent improvements even on TEMPLAR Hard split. In contrast, introducing a cross-encoder (Zeranker2) substantially degrades both NLP and IR performance (Table 20, Appendix G), suggesting that general-purpose cross-encoders may struggle to capture log-specific structural and lexical distinction.}

\section{\hl{Deployment and Industrial Impact}}
\label{sec:deployment}

ATLAS is deployed as a containerized microservice to support quality assurance triage across complex software suites spanning hardware, hypervisors, and hybrid cloud environments, processing 30K tests weekly with peak log bundles reaching 100\,GB. Previously, the end-to-end regression cycle—including full test execution and manual triage—required approximately two weeks. With ATLAS, this total cycle is reduced to one week, with the human review phase taking only 2--3 days. The triage process for each failed test is now streamlined to 3--4 minutes; within this window, the log search process—comprising template identification and log retrieval—completes in under 30 seconds, replacing manual grep-driven inspection with an interactive RCA loop that returns results within seconds. 

To ensure retrieval precision, a confidence score of 0.85 or higher is used for high-confidence matches, while a threshold of 0.65 is applied in specific scenarios to prevent the loss of relevant information. The system is currently deployed with a training-free configuration, is designed for the transition to LogEmbed, which is currently in progress. Table~\ref{tab:industrial_gains} compares ATLAS against standard compression and 
retrieval alternatives on production bundles, demonstrating that ATLAS is the only approach achieving both high compression and adaptive semantic search. Full deployment architecture, operational statistics, and user benefit analysis are provided in Appendix H.


\begin{table}[t]
\centering
\small
\setlength{\tabcolsep}{3.5pt}
\renewcommand{\arraystretch}{1.10}

\begin{tabular}{lccc}
\toprule
\textbf{Method} &
\textbf{Size Reduction} &
\textbf{Searchable} &
\textbf{Adaptive Search} \\
\midrule

GZip
    & 93.56\% & No  & No \\

Bzip2
    & 95.70\% & No  & No \\

LogZip
    & 96.16\% & No  & No \\

CLP-based
    & 94.06\% & Yes & No \\

\textbf{ATLAS}
    & \textbf{98.00\%} & \textbf{Yes} & \textbf{Yes} \\

\bottomrule
\end{tabular}

\caption{Industrial comparison of compression efficiency and search capability relative to the original bundles. Traditional compressors (like LogZip~\cite{8952406}, CLP-based compression~\cite{273737}) achieve high storage reduction but sacrifice searchability (takes days). ATLAS maintains searchability (in minutes) while enabling semantic retrieval with the highest compression ratio.}
\label{tab:industrial_gains}
\end{table}


\section{Conclusion}

In this work, we introduced \textbf{ATLAS}, an agentic,
template-centric log search framework for industrial RCA, and
\textbf{LogEmbed}, a log-specific contrastive encoder. ATLAS substantially outperforms strong baselines with CL fine-tuning yielding the largest gains on semantically demanding NL
queries, precisely where general-purpose encoders fail. Through the
release of the \textbf{TEMPLAR} benchmark and extensive evaluation on
both public and internal production logs, we demonstrate that compact,
log-specific embeddings deliver robust, query-agnostic retrieval
suited to real-world, engineer-in-the-loop debugging workflows.

\section*{Limitations}

\begin{itemize}
    \item \textbf{Partial domain coverage.} Although \textbf{LogEmbed}
    is contrastively fine-tuned on TEMPLAR, it is trained solely on
    LogHub logs and may not generalise uniformly to log formats,
    verbosity levels, and dumping policies across all industries and
    deployments without incremental fine-tuning on domain-specific data.

    \item \textbf{Benchmark scope.} TEMPLAR is constructed from public
    datasets; while internal log evaluations validate transfer, the
    benchmark does not capture the full diversity of proprietary
    production log distributions, and future work should expand
    coverage to additional systems and failure modes.

    \item \textbf{Cost-performance trade-off.} Frontier-scale models
    can better interpret complex log semantics but remain impractical
    for interactive RCA due to latency and cost constraints, creating
    an inherent trade-off between semantic expressiveness and
    industrial feasibility.
\end{itemize}

\section*{Ethical Considerations}

Our framework operates on publicly available system logs and is
intended solely for research and engineering support in debugging
and RCA. Contrastive training data is derived entirely from public
LogHub and RCAEval logs; no private or personally identifiable
information is used. Since query reformulation and synthetic
augmentation leverage large language models, inherited pretraining
biases may affect semantic interpretation for ambiguous queries and
the quality of generated template variants. Although template
abstraction reduces exposure of raw operational data, improper
deployment without appropriate access controls could still expose
sensitive system signals.

\bibliography{aaai2027}


\clearpage
\appendix

\section{Additional Benchmark Details}

\subsection{Template Generation Prompts}
\label{sec:appendix_prompts}

Figure \ref{fig:templar_prompts} shows the prompts used to generate the synthetic templates in TEMPLAR\_Corpus.

\begin{figure}[htbp]
\centering

\fbox{%
\begin{minipage}{0.9\columnwidth}
\scriptsize

\textbf{LogHub Template Augmentation Prompt}

\smallskip

\textbf{System Prompt:} \textit{
You are a controlled log template generator. Create realistic synthetic log templates that preserve the event semantics and structural pattern of the input. Do not invent new system events or change the failure condition. Preserve placeholder tokens exactly (e.g., \texttt{<*>}). Do not introduce new entities unless implied by the input template. Output must contain templates only, with no explanations.
}

\smallskip

\textbf{User Prompt:} Given the canonical log template below:

\begin{center}
\texttt{<ORIGINAL\_TEMPLATE>}
\end{center}

Generate exactly 7 synthetic variants subject to:
\begin{enumerate}
  \item Variants 1--3 are 10--20 words and structurally similar to the input.
  \item Variants 4--7 are 30--40 words and introduce realistic contextual noise while preserving event meaning.
  \item Preserve \texttt{<*>} and any structural markers exactly.
  \item Do not introduce new failure types, services, or unrelated components.
  \item Return only a valid JSON array of 7 strings with no additional text.
\end{enumerate}

\end{minipage}%
}

\smallskip

\fbox{%
\begin{minipage}{0.9\columnwidth}
\scriptsize

\textbf{RCAEval Template Augmentation Prompt}

\smallskip

\textbf{System Prompt:} \textit{
You are a controlled log template generator for long-form system log templates. Preserve the same failure category and execution semantics while introducing lexical variation. Maintain placeholders and parameter markers exactly as provided. Do not add new components, hosts, paths, or error types not implied by the input. Output must contain templates only, with no explanations.
}

\smallskip

\textbf{User Prompt:} Given the canonical log template below:

\begin{center}
\texttt{<ORIGINAL\_TEMPLATE>}
\end{center}

Generate exactly 5 synthetic variants subject to:
\begin{enumerate}
  \item Each variant preserves the same failure condition and event semantics.
  \item You may add controlled verbosity, but do not change the underlying meaning.
  \item Preserve all placeholders and structural markers exactly.
  \item Return only a valid JSON array of 5 strings with no additional text.
\end{enumerate}

\end{minipage}%
}

\caption{Prompt templates used for synthetic template generation in \textbf{TEMPLAR\_Corpus}.}
\label{fig:templar_prompts}
\end{figure}

\subsection{Detailed Benchmark Statistics}
\label{sec:appendix_stats}

\begin{figure}[htbp]
    \centering
    \begin{minipage}{0.45\columnwidth}
        \centering
        \includegraphics[width=\linewidth]{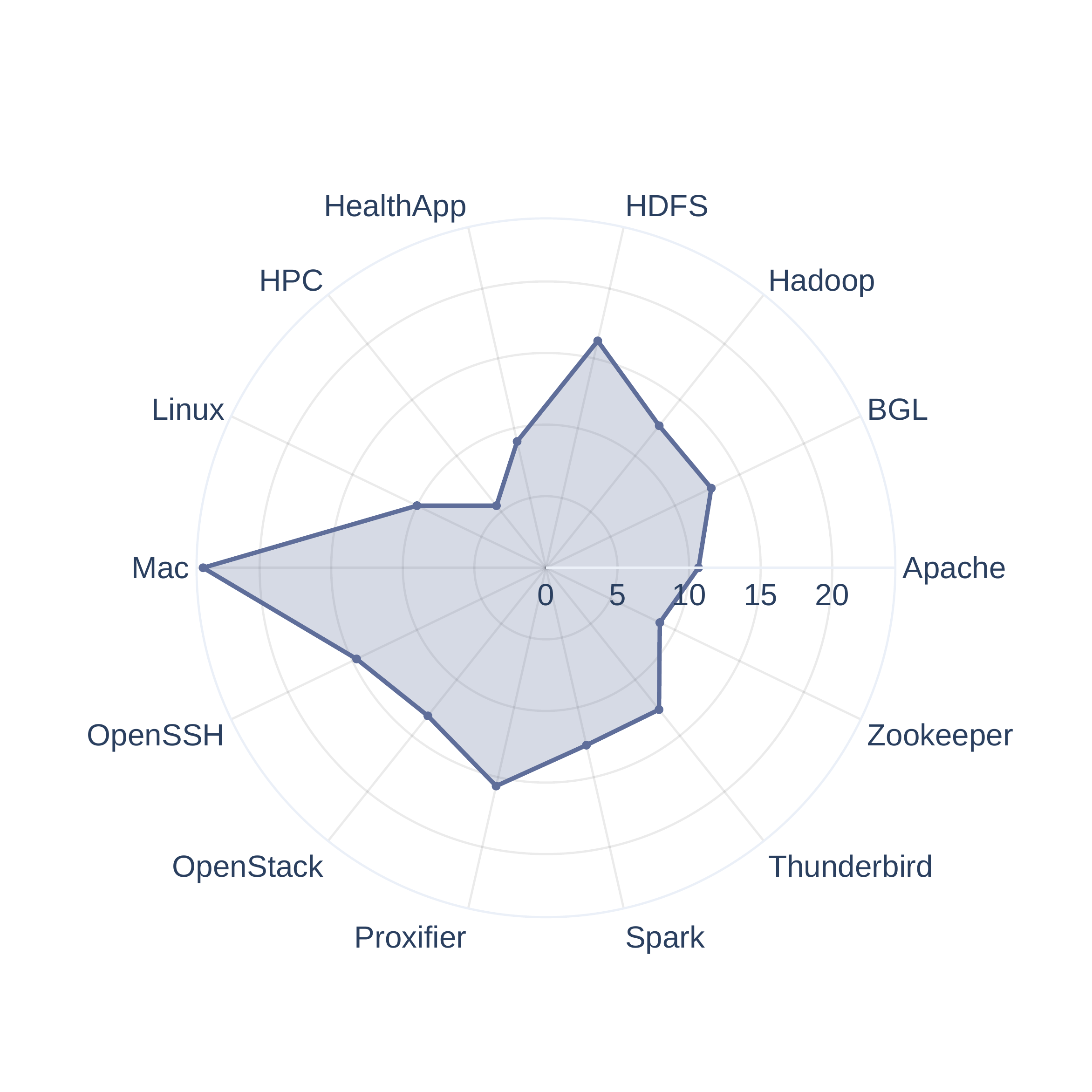}
    \end{minipage}
    \hfill
    \begin{minipage}{0.45\columnwidth}
        \centering
        \includegraphics[width=\linewidth]{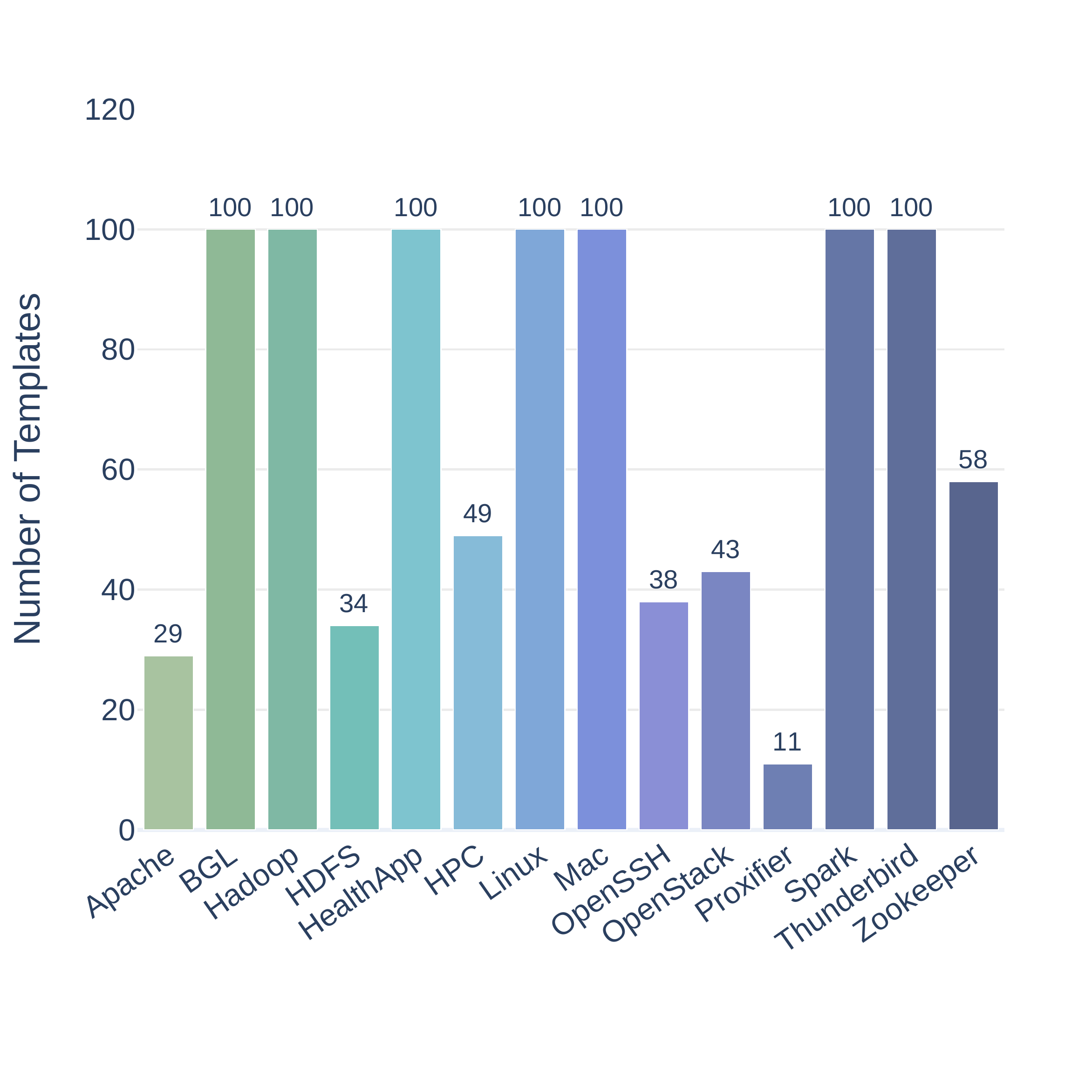}
    \end{minipage}
    \caption{ \scriptsize
    (a) Top - The average number of tokens per template across different LogHub sources, illustrating variation in template length.
    (b) Bottom - The number of unique templates per source, highlighting dataset scale and distribution across heterogeneous logging systems.
    }
    \label{fig:templar_stats}
\end{figure}

TEMPLAR\_Bench spans 15 heterogeneous log sources from LogHub 2.0, covering distributed systems, operating systems, and application services. Figure \ref{fig:templar_stats} shows that the benchmark exhibits substantial structural diversity, with average template lengths ranging from short log signatures (e.g., HPC, Zookeeper) to long, highly variable templates (e.g., Mac). The number of raw log lines per source varies from thousands to tens of millions, highlighting the scale disparity typical of production environments. After augmentation, the full \textbf{TEMPLAR\_Corpus} contains 23,343 and \textbf{TEMPLAR\_Bench} contains 1,372 templates, with synthetic variants increasing lexical diversity while preserving log semantics. Tables~\ref{tab:bench_stat} and~\ref{tab:corpus_stat} summarize the overall benchmark and corpus statistics for LogHub split, while Table~\ref{tab:rcaeval_stats} reports detailed statistics for the RCAEval split.


\begin{table}[htbp]
\centering
\scriptsize
\setlength{\tabcolsep}{2.5pt}
\renewcommand{\arraystretch}{1.05}

\begin{tabular}{@{}lrrrrr@{}}
\toprule
\textbf{Source} & \textbf{Temp} & \textbf{AvgTok} & \textbf{MaxTok} & \textbf{MinTok} & \textbf{Logs} \\
\midrule
Apache & 29 & 10.66 & 30 & 3 & 139,523 \\
BGL & 100 & 12.82 & 93 & 2 & 604,211 \\
Hadoop & 100 & 12.69 & 73 & 2 & 47,232 \\
HDFS & 34 & 16.26 & 42 & 4 & 33,502,856 \\
HealthApp & 100 & 9.05 & 46 & 2 & 159,705 \\
HPC & 49 & 5.55 & 17 & 1 & 560,205 \\
Linux & 100 & 10.00 & 67 & 1 & 4,015 \\
Mac & 100 & 23.95 & 143 & 4 & 18,387 \\
OpenSSH & 38 & 14.68 & 36 & 5 & 1,872,926 \\
OpenStack & 43 & 13.23 & 39 & 5 & 515,772 \\
Proxifier & 11 & 15.64 & 24 & 7 & 63,960 \\
Spark & 100 & 12.71 & 108 & 3 & 4,493,258 \\
Thunderbird & 100 & 12.67 & 35 & 2 & 501,124 \\
Zookeeper & 58 & 8.83 & 42 & 2 & 138,664 \\
\bottomrule
\end{tabular}

\caption{\scriptsize TEMPLAR\_Bench\ LogHub Statistics. 
\textbf{Temp}: number of unique templates per source. 
\textbf{AvgTok}, \textbf{MaxTok}, \textbf{MinTok}: average, maximum, and minimum template tokens. 
\textbf{Logs}: total number of raw log lines in the source corpus.}
\label{tab:bench_stat}
\end{table}


\begin{table}[htbp]
\centering
\scriptsize
\setlength{\tabcolsep}{2pt}
\renewcommand{\arraystretch}{1.10}

\begin{tabular}{
@{}
p{0.18\columnwidth}
R{0.09\columnwidth}
R{0.09\columnwidth}
R{0.10\columnwidth}
R{0.12\columnwidth}
R{0.12\columnwidth}
R{0.12\columnwidth}
@{}
}
\toprule
\textbf{Source} & \textbf{Temp} & \textbf{Orig} & \textbf{Synth} &
\textbf{AvgTok} & \textbf{MaxTok} & \textbf{MinTok} \\
\midrule
Apache & 174 & 29 & 145 & 23.45 & 61 & 3 \\
BGL & 1,900 & 320 & 1,580 & 25.06 & 93 & 1 \\
Hadoop & 1,416 & 236 & 1,180 & 24.61 & 90 & 2 \\
HDFS & 276 & 46 & 230 & 27.17 & 60 & 4 \\
HealthApp & 936 & 156 & 780 & 20.92 & 62 & 2 \\
HPC & 439 & 74 & 365 & 21.71 & 52 & 1 \\
Linux & 2,028 & 338 & 1,690 & 22.54 & 89 & 1 \\
Mac & 3,711 & 626 & 3,085 & 30.02 & 143 & 2 \\
OpenSSH & 228 & 38 & 190 & 25.21 & 69 & 5 \\
OpenStack & 288 & 48 & 240 & 24.28 & 57 & 3 \\
Proxifier & 66 & 11 & 55 & 26.58 & 49 & 7 \\
Spark & 1,411 & 236 & 1,175 & 24.90 & 108 & 3 \\
Thunderbird & 7,441 & 1,241 & 6,200 & 24.65 & 138 & 1 \\
Zookeeper & 534 & 89 & 445 & 22.38 & 68 & 2 \\
\bottomrule
\end{tabular}

\caption{\scriptsize TEMPLAR\_Corpus Statistics After Augmentation.
\textbf{Temp}: total templates. 
\textbf{Orig}: original templates. 
\textbf{Synth}: synthetic templates. 
\textbf{AvgTok}, \textbf{MaxTok}, \textbf{MinTok}: average, maximum, and minimum template token length.}
\label{tab:corpus_stat}
\end{table}


\begin{table}[htbp]
\centering
\small
\setlength{\tabcolsep}{4pt}
\renewcommand{\arraystretch}{1.10}

\begin{tabular}{@{}p{0.4\columnwidth}lc@{}}
\toprule

\textit{Templates}
& Template Count & 499 \\
& Min Tokens & 5 \\
& Max Tokens & 875 \\
& Mean Tokens & 260.13 \\
& Median Tokens & 206.00 \\

\midrule

\textit{Fault Service Distribution}
& ts-auth-service & 182 \\
& ts-route-service & 367 \\
& Total synthetic variants & 1996 \\
& Avg. variants per event & 4.00 \\

\bottomrule
\end{tabular}

\caption{\scriptsize Summary statistics for the RCAEval split of the TEMPLAR dataset, including template token length distribution, service-level counts, and synthetic query expansion details.}
\label{tab:rcaeval_stats}
\end{table}

\subsection{TEMPLAR\_Bench Construction Algorithm}
\label{apdx:templar_algo}

Detailed TEMPLAR\_Bench construction algorithm is shown in Algorithm~\ref{algo:templar_bench}. For each positive pair, we attach approximately eleven mined negatives. These include five same-event synthetic variants, two same-source templates with different event IDs, two lexically similar templates from different events, one shared diagnostic-keyword negative, and one random different-event negative. Lexical and diagnostic negatives are selected using IDF-weighted token overlap, while rejecting candidates that share the same event identity as the positive template.

\begin{algorithm}[htbp]
\caption{TEMPLAR\_Bench (LogHub-split) Construction}
\label{algo:templar_bench}

\small
\begin{algorithmic}[1]

\REQUIRE Templates by source $\{\mathcal{T}_s\}_{s=1}^{S}$,
         log lines $\{\mathcal{L}(T)\}$,
         LLM $\mathcal{M}_{\text{NL}}$
\ENSURE Benchmark set $\mathcal{B}$

\STATE $\mathcal{B} \gets \emptyset$

\FOR{each source $s \in \{1,\dots,S\}$}
    \STATE $\mathcal{B}_s \gets \emptyset$
    \STATE $\mathcal{T}_s=\{T_{s,i}\}_{i=1}^{N_s}$,\quad
           $n \gets |\mathcal{T}_s|$

    \IF{$n \ge 100$}
        \STATE Sample $\tilde{\mathcal{T}}_s \subset \mathcal{T}_s$
               with $|\tilde{\mathcal{T}}_s|=100$
        \FOR{each template $T \in \tilde{\mathcal{T}}_s$}
            \STATE Select log line $\ell \in \mathcal{L}(T)$
            \STATE $q^{NL} \gets \mathcal{M}_{\text{NL}}(\ell)$
            \STATE $b \gets
            (s,\; tid(T),\; tpl(T),\; \ell,\; q^{NL},\; cnt(T))$
            \STATE $\mathcal{B}_s \gets
            \mathcal{B}_s \cup \{b\}$
        \ENDFOR
    \ELSE
        \FOR{each template $T \in \mathcal{T}_s$}
            \STATE $\tilde{\mathcal{L}}(T)\subseteq\mathcal{L}(T)$
                   with $|\tilde{\mathcal{L}}(T)|\le3$
            \FOR{each $\ell \in \tilde{\mathcal{L}}(T)$}
                \STATE $q^{NL} \gets
                       \mathcal{M}_{\text{NL}}(\ell)$
                \STATE $b \gets
                (s,\; tid(T),\; tpl(T),\; \ell,\; q^{NL},\; cnt(T))$
                \STATE $\mathcal{B}_s \gets
                       \mathcal{B}_s \cup \{b\}$
                \IF{$|\mathcal{B}_s|=100$}
                    \STATE \textbf{break}
                \ENDIF
            \ENDFOR
            \IF{$|\mathcal{B}_s|=100$}
                \STATE \textbf{break}
            \ENDIF
        \ENDFOR
    \ENDIF

    \STATE $\mathcal{B} \gets
           \mathcal{B} \cup \mathcal{B}_s$
\ENDFOR

\STATE \textbf{Return} $\mathcal{B}$

\end{algorithmic}
\end{algorithm}


\begin{table}[htbp]
\centering
\scriptsize
\setlength{\tabcolsep}{3pt}
\renewcommand{\arraystretch}{1.05}

\begin{tabularx}{\columnwidth}{
    @{}
    >{\ttfamily\raggedright\arraybackslash}p{0.64\columnwidth}
    >{\raggedright\arraybackslash}X
    @{}
}
\toprule
\textbf{\normalfont LSU Unit} & \textbf{LSU-like (NL Form)} \\
\midrule
member\_delete & Deleting a member \\
haltcluster & Cluster shutdown \\
psu failure & Power supply unit failure \\
aborted & stopped \\
TaskAttempt & task attempt \\
getWriteDB & write database \\
LastDataMinute & last minute of data \\
startListenerChange & Listener change initiated \\
totalTime & completed in \\
initBinder() & Initializing binder \\
packageName & package name \\
java.net.UnknownHostException & unknown host exception \\
setGoalNotificationShowStatus & Goal notification display status set \\
\bottomrule
\end{tabularx}

\caption{Mapping from structured LSU units to LSU-like natural language forms curated using frontier models like GPT-4o}
\label{tab:lsu_mapping}
\end{table}

\begin{table*}[htbp]
\centering
\small
\setlength{\tabcolsep}{3pt}
\renewcommand{\arraystretch}{1.10}

\begin{tabular}{
    @{}
    p{0.10\textwidth}
    p{0.28\textwidth}
    p{0.28\textwidth}
    p{0.28\textwidth}
    @{}
}
\toprule
\textbf{Source} &
\textbf{EventTemplate} &
\textbf{LL (Log Line)} &
\textbf{NL (Natural Language Query)} \\
\midrule

\textbf{Zookeeper} 
& Exception when using channel: for id \textcolor{BrickRed}{<*>} my id = \textcolor{BrickRed}{<*>} error = java.net.SocketException: Broken pipe
& Exception when using channel: for id \textcolor{RoyalBlue}{3} my id = \textcolor{RoyalBlue}{1} error = java.net.SocketException: Broken pipe
& SocketException occurred due to a broken pipe while using channel with ID 3, where my ID is 1. \\

\midrule

\textbf{Thunderbird}
& \textcolor{BrickRed}{<*>} pages\_scanned:\textcolor{BrickRed}{<*>} all\_unreclaimable? \textcolor{BrickRed}{<*>}
& \textcolor{RoyalBlue}{active:5896kB present:7323648kB} pages\_scanned:\textcolor{RoyalBlue}{363} all\_unreclaimable? \textcolor{RoyalBlue}{no}
& Active memory is 5896 kB, total present memory is 7323648 kB, 363 pages scanned, none are unreclaimable. \\

\midrule

\textbf{BGL}
& SerialNumber(\textcolor{BrickRed}{<*>}) IpAddress(\textcolor{BrickRed}{<*>}) Status(\textcolor{BrickRed}{<*>})
& SerialNumber(\textcolor{RoyalBlue}{000...17bd}) IpAddress(\textcolor{RoyalBlue}{10.0.0.237}) Status(\textcolor{RoyalBlue}{A})
& Device with serial number ending in 16e842000d60e917bd at IP 10.0.0.237 has status A. \\

\midrule

\textbf{HDFS}
& Exception in receiveBlock for block \textcolor{BrickRed}{<*>} java.io.EOFException
& Exception in receiveBlock for block \textcolor{RoyalBlue}{blk\_-4567777441263358151} java.io.EOFException
& An EOFException occurred while receiving block blk\_4241467193520768333. \\

\bottomrule
\end{tabular}

\caption{
Qualitative examples from \textbf{TEMPLAR\_Bench} (LogHub Split). \textbf{LL} denotes the original log line instance containing concrete parameter values, while \textbf{NL} denotes a semantically equivalent natural language query describing the same event. These examples illustrate the lexical variability and structural differences between raw log lines and user-formulated queries that ATLAS must bridge at the template level. \textcolor{RoyalBlue}{Blue} indicates LCUs (Log Contrastive Units), \textcolor{BrickRed}{Red} indicates masked LCUs}
\label{tab:qualitative_examples}
\end{table*}

\subsection{LSU-to-Natural Language Normalization}

Table~\ref{tab:lsu_mapping} illustrates representative mappings between raw LSU units observed in system logs and their corresponding LSU-like natural language expressions. This mapping serves as an intermediate normalization layer for NL queries, enabling structured log tokens to be interpreted in semantically meaningful form without altering their operational intent. By standardizing the expression of domain-specific identifiers and function names, the mapping supports consistent query reformulation and reduces ambiguity during retrieval.

\subsection{Qualitative Examples}
\label{apdx:qual}

Table~\ref{tab:qualitative_examples} presents representative qualitative examples from TEMPLAR\_Bench, highlighting the gap between structured log templates, concrete log-line instances (LL), and semantically equivalent natural language (NL) queries. These examples illustrate the lexical variation, parameter abstraction, and OOV token challenges that motivate template-centric retrieval and query reformulation in ATLAS.

\section{Contrastive Learning}

\subsection{Contrastive Training Data Details}
\label{apdx:contrastive_data}

We construct contrastive training data from 3,488 LogHub events. Splits are performed at the event level using a fixed random seed, ensuring that all queries, templates, and synthetic variants associated with the same event remain in the same partition. Each event contributes up to two positive pairs: one from the raw log line to the canonical template and one from the natural-language query to the canonical template. Pairs where the query is identical to the canonical template are removed to avoid trivial matches. Table \ref{tab:contrastive_split_stats}, \ref{tab:contrastive_negative_stats} show the event split and hard negatives statistics.


\begin{table}[htbp]
\centering
\small
\setlength{\tabcolsep}{5pt}
\renewcommand{\arraystretch}{1.10}

\begin{tabular}{@{}lrrr@{}}
\toprule
\textbf{Split} & \textbf{Events} & \textbf{Training Pairs} & \textbf{Eval Queries} \\
\midrule
Train & 2,790 & 5,083 & 5,580 \\
Dev   & 348   & 634   & 696   \\
Test  & 350   & 635   & 700   \\
\midrule
Total & 3,488 & 6,352 & 6,976 \\
\bottomrule
\end{tabular}

\caption{Event-level splits used for contrastive training and retrieval evaluation.}
\label{tab:contrastive_split_stats}
\end{table}


\begin{table}[htbp]
\centering
\small
\setlength{\tabcolsep}{4pt}
\renewcommand{\arraystretch}{1.10}

\begin{tabular}{@{}p{0.72\columnwidth}r@{}}
\toprule
\textbf{Negative Type} & \textbf{Count per Pair} \\
\midrule
Same-event synthetic variant            & 5       \\
Same-source, different event ID         & 2       \\
Lexically similar, different event ID   & 2       \\
Shared diagnostic keyword, different event & 1    \\
Random different event                  & 1       \\
\midrule
Total                                   & $\sim$11 \\
\bottomrule
\end{tabular}

\caption{Hard-negative composition used for contrastive data construction.}
\label{tab:contrastive_negative_stats}
\end{table}


\begin{table}[htbp]
\centering
\small
\setlength{\tabcolsep}{5pt}
\renewcommand{\arraystretch}{1.10}

\begin{tabular}{@{}lc@{}}
\toprule
\textbf{Negative Type} & \textbf{Count} \\
\midrule
Same-event synthetic variant            & 5 \\
Same-source, different event            & 2 \\
Lexically similar, different event      & 2 \\
Shared diagnostic keyword               & 1 \\
Random different event                  & 1 \\
\midrule
Total                                   & ${\sim}11$ \\
\bottomrule
\end{tabular}

\caption{Hard-negative composition per training pair.}
\label{tab:negative_types}
\end{table}

\begin{table*}[htbp]
\centering
\small
\setlength{\tabcolsep}{4pt}
\renewcommand{\arraystretch}{1.08}

\begin{tabular}{
@{}
p{0.11\textwidth}
p{0.37\textwidth}
p{0.46\textwidth}
@{}
}
\toprule
\textbf{Query type} & \textbf{Query / Positive} & \textbf{Hard negatives (type)} \\
\midrule

\textbf{LL} \newline (Thunderbird) &
  \textit{Query:} \texttt{Cannot open file /var/log/... (Too many open files)} \newline
  \textit{Positive:} \texttt{Cannot open file <*> for writing (Too many open files)} &
  \texttt{Unable to open file <*> due to insufficient resources...} \textit{[synthetic]} \newline
  \texttt{can't open <*>: Too many open files in system} \textit{[lexical, $s$=9.37]} \newline
  \texttt{Cannot open file <*> for writing (No such file or directory)} \textit{[diagnostic]} \\

\midrule

\textbf{NL} \newline (Apache) &
  \textit{Query:} \texttt{Check if the system is using OpenLDAP LDAP SDK.} \newline
  \textit{Positive:} \texttt{LDAP: Built with OpenLDAP LDAP SDK} &
  \texttt{LDAP: Constructed using OpenLDAP LDAP SDK} \textit{[synthetic]} \newline
  \texttt{LDAP: Formed with OpenLDAP LDAP SDK} \textit{[synthetic]} \\

\midrule

\textbf{LL} \newline (Thunderbird) &
  \textit{Query:} \texttt{megaraid: \#19\# (Release Date: Mon Mar 07 ...)} \newline
  \textit{Positive:} \texttt{megaraid: <*> (Release Date: <*>)} &
  \texttt{megaraid: <*> (Date of Release: <*>)} \textit{[synthetic]} \newline
  \texttt{<*> (Release Date: <*>)} \textit{[lexical, $s$=7.83, different event]} \\

\bottomrule
\end{tabular}

\caption{Qualitative contrastive training examples. Each row shows a
query, its gold canonical template, and a subset of mined hard
negatives with their strategy type. Strategies are defined in
Table~\ref{tab:negative_types}.}
\label{tab:negative_examples}
\end{table*}

\subsection{Hard Negative Mining and Qualitative Examples}
\label{apdx:negative_mining}

For each positive pair $(\mathbf{q}, T^{+})$, we mine approximately 11 hard
negatives offline before training. Negatives are added in priority
order with a global deduplication set per pair to prevent the same
template appearing twice. Table~\ref{tab:negative_types} summarises
the five strategies and their per-pair counts.

\paragraph{Lexical scoring.} Strategies 3 and 4 rank candidates using
an IDF-weighted token overlap score. Given query token set $Q$ and
candidate token set $D$:
\begin{equation}
s(Q,D) = |Q \cap D|
       + a.\,\overline{\mathrm{IDF}}(Q \cap D)
       + b.\,\mathrm{J}(Q,D)
\label{eq:lexical_score}
\end{equation}
where $\overline{\mathrm{IDF}}$ is the mean IDF of shared tokens over
the 3,488-document pool, and
$\mathrm{J}(Q,D) = |Q \cap D|\,/\,|Q \cup D|$.
Candidates sharing the same event identity as $T^{+}$ are rejected
before scoring. Here, a is 0.75, and b is 1.50.

\paragraph{Qualitative examples.}
Table~\ref{tab:negative_examples} shows representative training
instances. The same-event synthetic variants (Strategy~1) are the
hardest distractors: they are semantically correct paraphrases of the same event but are not the canonical template. Lexical negatives (Strategy~3) share surface tokens yet belong to a different event, testing whether the encoder can distinguish event identity from phrasing overlap.

\subsection{Contrastive Training Hyperparameters}
\label{apdx:contrastive_hparams}

We train all contrastive embedding models using the same optimization setup for consistency across backbones. Training is performed with HuggingFace Accelerate and SentenceTransformers on four GPUs using bf16 mixed precision. For each query, one canonical positive and a sampled subset of mined hard negatives are used in the multi-negative InfoNCE objective. 
Detailed hyperparameters are shown in Table~\ref{tab:contrastive_hparams}.


\begin{table}[htbp]
\centering
\small
\setlength{\tabcolsep}{4pt}
\renewcommand{\arraystretch}{1.08}

\begin{tabular}{
@{}
p{0.30\columnwidth}
p{0.62\columnwidth}
@{}
}
\toprule
\textbf{Hyperparameter} & \textbf{Value} \\
\midrule
Framework        & HuggingFace Accelerate + SentenceTransformers \\
Distributed      & 4 GPUs (DDP), bf16 mixed precision \\
Base models      & EmbeddingGemma-300M, Nomic-Embed-Text-v1.5,
                   all-MiniLM-L6-v2, Qwen3-Embedding-0.6B \\
Max seq.\ length & 256 tokens \\
Epochs           & 3 \\
Per-device batch & 16 \\
Grad.\ accum.\   & 1 \\
Effective batch  & 64 queries/step \\
Loss             & Multi-negative InfoNCE \\
Temperature $\tau$ & 0.05 \\
Normalization    & L2 (unit vectors) \\
Optimizer        & AdamW \\
Learning rate    & $2\times10^{-5}$ \\
Weight decay     & 0.01 \\
LR schedule      & Linear warmup + decay \\
Warmup ratio     & 0.10 \\
Eval batch size  & 128 \\
Top-$k$ eval     & 10 \\
Random seed      & 42 \\
\bottomrule
\end{tabular}

\caption{Hyperparameters for contrastive training across all
         embedding backbones.}
\label{tab:contrastive_hparams}
\end{table}

\section{Detailed Natural Language Retrieval Agent ($\mathcal{A}_{NL}$)}
\label{apdx:appendix_atlas}

Natural language queries $\mathbf{q}^{NL}$ describe system behavior at a semantic level and typically exhibit weak lexical alignment with stored templates. Direct dense retrieval therefore produces degraded performance when using compact embedding models. To address this mismatch, ATLAS reformulates $\mathbf{q}^{NL}$ into a structurally grounded query representation before retrieval.

\paragraph{LSU-like structure extraction.}
Similar to the notion of Log Static Units (LSUs), we first extract LSU-like structural components from the natural language query. A lightweight LLM\footnote{\texttt{microsoft/Phi-4-mini-instruct}} maps the input query to a structural representation
$
\mathbf{q}^{LSU}=\psi(\mathbf{q}^{NL}),
$
where $\mathbf{q}^{LSU}$ captures invariant system log semantics implied by the query. In industrial deployments, engineers maintain a domain-specific mapping between canonical LSUs and their natural language expressions. Formally, we maintain a domain mapping $\mathcal{M}:\mathcal{Q}^{LSU}\rightarrow\mathcal{T}^{LSU}$  that projects extracted query structures to canonical template-level LSUs. To simulate this process in TEMPLAR, we construct $\mathcal{M}$ using LLM-assisted generation (examples provided in Table ~\ref{tab:lsu_mapping}).

\paragraph{Agentic query reformulation via LLM council.}
Given the natural language query $\mathbf{q}^{NL}$, its structural representation $\mathbf{q}^{LSU}$, and the mapping $\mathcal{M}$, ATLAS performs agentic query reformulation inspired by the LLM Council paradigm.\footnote{\url{https://github.com/karpathy/llm-council}} We first generate candidate reformulations
$
\tilde{\mathbf{q}}_j = \rho(\mathbf{q}^{NL}, \mathbf{q}^{LSU}, \mathcal{M}),
$
using high-capacity LLMs.\footnote{Reviewer models: \texttt{meta-llama/Llama-3.3-70B-Instruct}, \texttt{openai/gpt-oss-120b}} Each candidate $\tilde{\mathbf{q}}_j$ is evaluated by multiple reviewer models that assign confidence scores $c_j^{(1)}, c_j^{(2)}$ measuring structural consistency with template semantics. A chairman model\footnote{\texttt{gpt-4o}} aggregates reviewer feedback and selects the final reformulated query
\[
\tilde{\mathbf{q}}^* = \argmax_{\tilde{\mathbf{q}}_j}
\Phi\big(c_j^{(1)}, c_j^{(2)}\big),
\]
where $\Phi(\cdot)$ denotes the chairman aggregation function.

The selected reformulated query $\tilde{\mathbf{q}}^*$ is then used for template retrieval,
$
T^*=\argmax_{T_i\in\mathcal{T}} f(\tilde{\mathbf{q}}^*,T_i).
$

\section{Additional Algorithms}
\label{apdx:template_aug_algo}

The detailed algorithm for template augmentation with semantic filtration is shown in Algorithm~\ref{alg:template_aug}.


\begin{algorithm}[htbp]
\caption{Template Augmentation with Semantic Filtration}
\label{alg:template_aug}

\begin{algorithmic}[1]

\REQUIRE Base templates $\mathcal{T}=\{T_i\}$, threshold $\tau$
\ENSURE Augmented template set $\mathcal{T}'$

\FOR{each template $T_i \in \mathcal{T}$}
    \STATE Generate candidate variants $\{V_{ij}\}$

    \FOR{each variant $V_{ij}$}
        \STATE
        $s_{ij} \gets
        \frac{\mathbf{e}(T_i)\cdot \mathbf{e}(V_{ij})}
        {\|\mathbf{e}(T_i)\|\,\|\mathbf{e}(V_{ij})\|}$
    \ENDFOR

    \STATE $\mathcal{V}_i^{*} \gets
    \{V_{ij} \mid s_{ij} \ge \tau\}$

    \STATE Select top-$k$ variants
    $\tilde{\mathcal{V}}_i \subseteq \mathcal{V}_i^{*}$

    \STATE $\mathcal{T}' \gets
    \mathcal{T}' \cup \{T_i\} \cup \tilde{\mathcal{V}}_i$
\ENDFOR

\STATE \textbf{Return} $\mathcal{T}'$

\end{algorithmic}
\end{algorithm}

\section{Detailed Experiments}
\label{apdx:exp_details}

We experiment with four compact embedding backbones for template
indexing and query encoding: all-MiniLM-L6-v2~\cite{reimers-gurevych-2019-sentence},
embeddinggemma-300m~\cite{vera2025embeddinggemmapowerfullightweighttext},
nomic-embed-text-v1.5~\cite{nussbaum2024nomic}, and
Qwen3-Embedding-0.6B~\cite{qwen3embedding}. Each backbone is
evaluated in two configurations: a \textbf{pretrained (Pre)} setting
using the off-the-shelf model, and a \textbf{contrastively fine-tuned
(CL)} setting using \textbf{LogEmbed}, trained with the multi-negative
InfoNCE objective over hard-mined negatives.
Indexed embeddings are stored in
two vector database architectures: FAISS~\cite{johnson2019billion}
for high-speed similarity search, and
PostgreSQL\footnote{\url{https://www.postgresql.org/}{PostgreSQL}}
with PGVector\footnote{\url{https://github.com/pgvector/pgvector}{PGVector}}
for production-grade persistence and lifecycle management, where the
latter demonstrated superior maintainability in industrial deployment.
For training-free enhanced configurations, \textbf{LL queries} use
BM25 lexical reranking over dense top-$k$ candidates and \textbf{NL
queries} use the agentic query reformulation pipeline. We further
compare against \textbf{ColBERTv2}~\cite{santhanam-etal-2022-colbertv2}
and \textbf{SC-MAR} (self-corrective multi-agent RAG using Nemotron)
as strong retrieval baselines.

\noindent\textbf{Evaluation.} Retrieval effectiveness is evaluated
using standard IR metrics including Precision@$k$, Recall@$k$,
Hit@$k$, NDCG@$k$~\cite{10.1145/345508.345545}, Mean Reciprocal
Rank (MRR)~\cite{Craswell2009}, and Average Precision (AP). For NL
reformulation quality, we additionally report BLEU,
ROUGE-1/2/L~\cite{papineni-etal-2002-bleu,lin-2004-rouge} and
BERTScore-F1~\cite{zhang2020bertscore}. We define an \emph{IR Match
Ratio} as a token-overlap threshold criterion used to determine
whether a retrieved template is considered relevant. To prevent data
leakage, CL evaluations use a decontaminated TEMPLAR subset (626
pairs) with test events held out from training, rather than the full
benchmark ($\sim$1,500 pairs). Beyond accuracy, we measure system
latency, indexing speed, and relative compute cost across
configurations, and incorporate engineer feedback scores to assess
practical utility in interactive RCA workflows.

\section{Detailed Results}
\label{apdx:res}

\subsection{Training-Free Agentic Pipeline.}
\label{apdx:train_free}

For settings where contrastive fine-tuning is not feasible, ATLAS
provides an inference-only agentic pipeline combining BM25 lexical reranking (LL queries) and LLM-based query reformulation (NL queries) on top of pretrained embeddings. This training-free configuration already substantially outperforms vanilla pretrained retrieval, demonstrating that the agentic retrieval strategy alone provides meaningful gains independent of representation learning with CL fine-tuning, providing further improvements on top.



\begin{figure*}[htbp]
    \centering

    \begin{minipage}[t]{0.48\textwidth}
        \centering
        \includegraphics[width=\linewidth]{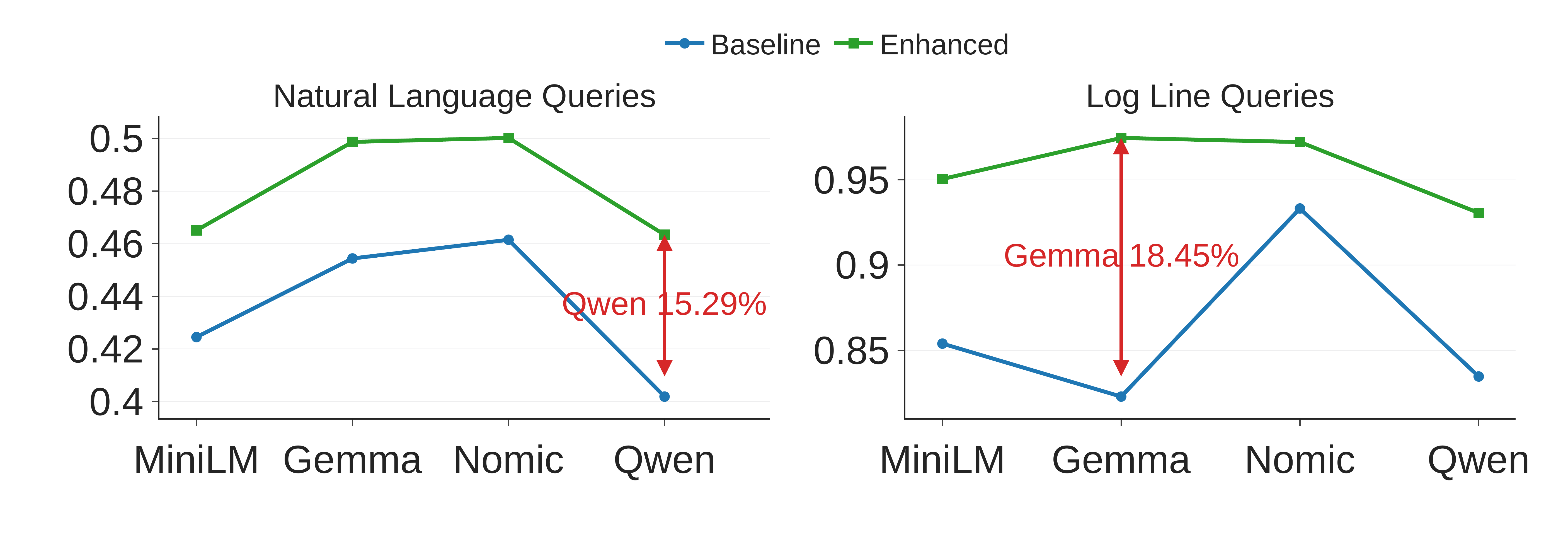}
    \end{minipage}
    \hfill
    \begin{minipage}[t]{0.48\textwidth}
        \centering
        \includegraphics[width=\linewidth]{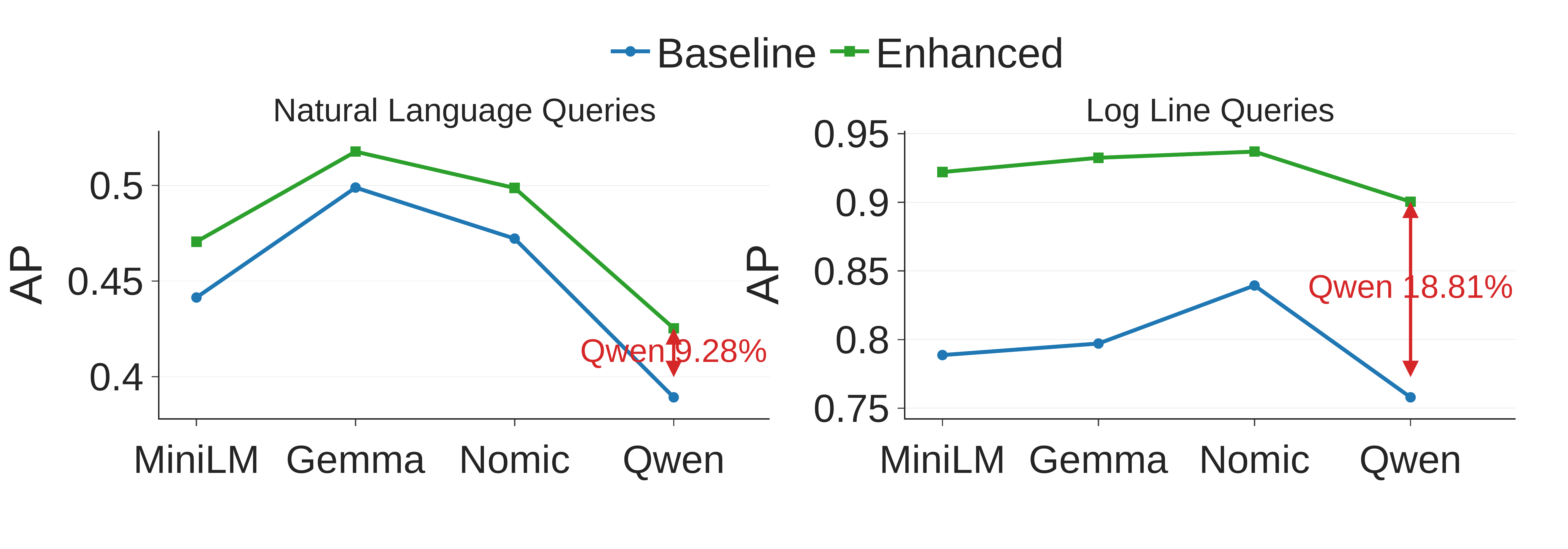}
    \end{minipage}

    \caption{
    (a) Left - Automated NLP evaluation (Avg. of BLEU, ROUGE-1/2/L, and BERTScore) on \textbf{TEMPLAR\_Bench (LogHub split)} for Natural Language (NL) and Log Line (LL) queries across embedding models. Blue lines denote semantic baselines, and green lines denote the enhanced configurations (Query Reformulation for NL; BM25 reranking for LL). The red double-headed arrows highlight the largest relative improvements in each regime.
    (b) Right - Automated IR performance (AP) on \textbf{TEMPLAR\_Bench (LogHub split)} with IR match ratio = 0.7 using \textbf{FAISS}. Lines compare semantic baselines against Query Reformulation (NL) and BM25 reranking (LL) across embedding models. Red double-headed arrows indicate the largest relative improvement in AP within each regime.
    }
    \label{fig:nlp_ir_lines}
\end{figure*}

\begin{table*}[htbp]
\centering
\small
\setlength{\tabcolsep}{4pt}
\renewcommand{\arraystretch}{1.08}

\begin{tabular}{@{}lccccccc@{}}
\toprule
\textbf{Setup \& Model}
& \textbf{BLEU} & \textbf{R1} & \textbf{R2} & \textbf{RL}
& \textbf{BS} & \textbf{Avg.} & \textbf{\%Imp} \\
\midrule

\multicolumn{8}{c}{\textbf{Natural Language Queries}} \\
\midrule

\multicolumn{8}{l}{\textbf{Baseline (semantic retrieval, top-1)}} \\
\midrule
\textbf{MiniLM}   & 0.3035 & 0.4092 & 0.2784 & 0.4004 & 0.7312 & 0.4245 & -- \\
\textbf{Gemma}    & 0.3486 & 0.4403 & 0.2885 & 0.4321 & 0.7623 & \second{0.4544} & -- \\
\textbf{Nomic}    & 0.3501 & 0.4466 & 0.3235 & 0.4391 & 0.7480 & \best{0.4615} & -- \\
\textbf{Qwen}     & 0.3155 & 0.3721 & 0.2261 & 0.3635 & 0.7322 & 0.4019 & -- \\

\midrule
\multicolumn{8}{l}{\textbf{Query Reformulation}} \\
\midrule
\textbf{MiniLM}   & 0.3368 & 0.4543 & 0.3345 & 0.4463 & 0.7538 & 0.4651 & 9.5630 \\
\textbf{Gemma}    & 0.3818 & 0.4905 & 0.3548 & 0.4836 & 0.7829 & \second{0.4987} & \second{9.7584} \\
\textbf{Nomic}    & 0.3794 & 0.4898 & 0.3792 & 0.4836 & 0.7691 & \best{0.5002} & 8.3831 \\
\textbf{Qwen}     & 0.3846 & 0.4382 & 0.3011 & 0.4308 & 0.7626 & 0.4634 & \best{15.2921} \\

\midrule
\multicolumn{8}{c}{\textbf{Log Line Queries}} \\
\midrule

\multicolumn{8}{l}{\textbf{Baseline (semantic retrieval, top-1)}} \\
\midrule
\textbf{MiniLM}   & 0.7845 & 0.8678 & 0.8061 & 0.8666 & 0.9447 & \second{0.8539} & -- \\
\textbf{Gemma}    & 0.7091 & 0.8496 & 0.7708 & 0.8466 & 0.9380 & 0.8228 & -- \\
\textbf{Nomic}    & 0.9147 & 0.9409 & 0.8941 & 0.9400 & 0.9763 & \best{0.9332} & -- \\
\textbf{Qwen}     & 0.7774 & 0.8439 & 0.7721 & 0.8412 & 0.9384 & 0.8346 & -- \\

\midrule
\multicolumn{8}{l}{\textbf{Lexical / Non-neural Retrievers (top-1)}} \\
\midrule
\textbf{BM25}          & 0.9272 & 0.9332 & 0.9015 & 0.9327 & 0.9644 & \best{0.9318} & -- \\
\textbf{GloVe-6B-300}  & 0.8503 & 0.8244 & 0.7894 & 0.8241 & 0.9032 & 0.8383 & -- \\
\textbf{GloVe-42B-300} & 0.8586 & 0.8406 & 0.8079 & 0.8401 & 0.9132 & \second{0.8521} & -- \\

\midrule
\multicolumn{8}{l}{\textbf{BM25 Reranker (top-$k$ candidates, selected top-1)}} \\
\midrule
\textbf{MiniLM}   & 0.9322 & 0.9601 & 0.9201 & 0.9599 & 0.9800 & 0.9505 & 11.3125 \\
\textbf{Gemma}    & 0.9679 & 0.9833 & 0.9465 & 0.9829 & 0.9925 & \best{0.9746} & \best{18.4526} \\
\textbf{Nomic}    & 0.9647 & 0.9804 & 0.9447 & 0.9804 & 0.9909 & \second{0.9722} & 4.1795 \\
\textbf{Qwen}     & 0.9131 & 0.9385 & 0.8903 & 0.9377 & 0.9735 & 0.9306 & \second{11.4986} \\

\bottomrule
\end{tabular}

\caption{
Automated NLP metrics for template retrieval on \textbf{TEMPLAR\_Bench (LogHub split)} under two query regimes. 
Vector database used for experiments: \textbf{FAISS}. 
MiniLM = sentence-transformers/all-MiniLM-L6-v2; 
Gemma = google/embeddinggemma-300m; 
Nomic = nomic-ai/nomic-embed-text-v1.5; 
Qwen = Qwen/Qwen3-Embedding-0.6B. 
BS denotes BERTScore-F1. 
Avg. is the arithmetic mean of BLEU, ROUGE-1/2/L, and BS. 
\%Imp denotes relative improvement in Avg. of Query Reformulation or re-ranking over the respective semantic baseline. 
Best results are boldfaced, and second-best results are highlighted.}
\label{tab:nlp_metrics_templar}
\end{table*}

\begin{table*}[htbp]
\centering
\small
\setlength{\tabcolsep}{2.8pt}
\renewcommand{\arraystretch}{1.06}

\begin{tabular}{@{}lccccccccccc@{}}
\toprule
\textbf{Setup \& Model}
& \textbf{P@1} & \textbf{R@1} & \textbf{N@1} & \textbf{Hit@1}
& \textbf{P@5} & \textbf{R@5} & \textbf{N@5} & \textbf{Hit@5}
& \textbf{MRR} & \textbf{AP} & \textbf{\%Imp} \\
\midrule

\multicolumn{12}{c}{\textbf{Natural Language Queries}} \\
\midrule
\multicolumn{12}{l}{\textbf{Baseline (semantic retrieval)}} \\
\midrule
\textbf{MiniLM} & 0.3695 & 0.1424 & 0.3695 & 0.3695 & 0.2907 & 0.4992 & 0.4472 & 0.6808 & 0.4845 & 0.4414 & -- \\

\textbf{Gemma}  & 0.3671 & 0.1526 & 0.3671 & 0.3671 & 0.3242 & 0.5872 & 0.5088 & 0.7956 & 0.5297 & \best{0.4989} & -- \\

\textbf{Nomic}  & 0.4104 & 0.1559 & 0.4104 & 0.4104 & 0.3093 & 0.5193 & 0.4772 & 0.7154 & 0.5242 & \second{0.4722} & -- \\

\textbf{Qwen}   & 0.2767 & 0.1194 & 0.2767 & 0.2767 & 0.2387 & 0.4614 & 0.3913 & 0.6242 & 0.4061 & 0.3892 & -- \\

\midrule
\multicolumn{12}{l}{\textbf{Query Reformulation}} \\
\midrule
\textbf{MiniLM} & 0.4182 & 0.1628 & 0.4182 & 0.4182 & 0.3046 & 0.5154 & 0.4754 & 0.7083 & 0.5243 & 0.4706 & \second{6.6224} \\

\textbf{Gemma}  & 0.4387 & 0.1838 & 0.4387 & 0.4387 & 0.3322 & 0.5885 & 0.5303 & 0.8003 & 0.5702 & \best{0.5177} & 3.7701 \\

\textbf{Nomic}  & 0.4646 & 0.1803 & 0.4646 & 0.4646 & 0.3231 & 0.5290 & 0.5047 & 0.7311 & 0.5649 & \second{0.4987} & 5.6107 \\

\textbf{Qwen}   & 0.3373 & 0.1550 & 0.3373 & 0.3373 & 0.2514 & 0.4976 & 0.4338 & 0.6533 & 0.4542 & 0.4253 & \best{9.2758} \\

\midrule
\multicolumn{12}{c}{\textbf{Log Line Queries}} \\
\midrule
\multicolumn{12}{l}{\textbf{Baseline (semantic retrieval)}} \\
\midrule
\textbf{MiniLM} & 0.8750 & 0.4366 & 0.8750 & 0.8750 & 0.4327 & 0.7368 & 0.7966 & 0.9528 & 0.9094 & 0.7887 & -- \\

\textbf{Gemma}  & 0.8664 & 0.4363 & 0.8664 & 0.8664 & 0.4390 & 0.7543 & 0.8072 & 0.9788 & 0.9115 & \second{0.7971} & -- \\

\textbf{Nomic}  & 0.9465 & 0.4689 & 0.9465 & 0.9465 & 0.4616 & 0.7615 & 0.8441 & 0.9811 & 0.9614 & \best{0.8394} & -- \\

\textbf{Qwen}   & 0.8215 & 0.4637 & 0.8215 & 0.8215 & 0.3693 & 0.7219 & 0.7629 & 0.9049 & 0.8534 & 0.7579 & -- \\

\midrule
\multicolumn{12}{l}{\textbf{BM25 Reranker}} \\
\midrule
\textbf{MiniLM} & 0.9654 & 0.4905 & 0.9654 & 0.9654 & 0.5234 & 0.8608 & 0.9283 & 0.9717 & 0.9686 & 0.9221 & 16.9137 \\

\textbf{Gemma}  & 0.9843 & 0.4973 & 0.9843 & 0.9843 & 0.5228 & 0.8618 & 0.9364 & 0.9945 & 0.9881 & \second{0.9325} & \second{17.0003} \\

\textbf{Nomic}  & 0.9835 & 0.4922 & 0.9835 & 0.9835 & 0.5412 & 0.8556 & 0.9413 & 0.9906 & 0.9867 & \best{0.9370} & 11.6243 \\

\textbf{Qwen}   & 0.9324 & 0.5328 & 0.9324 & 0.9324 & 0.4519 & 0.8553 & 0.9026 & 0.9387 & 0.9352 & 0.9005 & \best{18.8115} \\

\bottomrule
\end{tabular}

\caption{
Automated IR metrics on \textbf{TEMPLAR\_Bench (LogHub split)} using \textbf{FAISS} with \textbf{IR Match Ratio = 0.7}, \textbf{Retrieved candidates = 20}. 
We report Precision@k (P@k), Recall@k (R@k), NDCG@k (N@k), and Hit@k at $k\in\{1,5\}$, along with MRR and Average Precision (AP)(@3 results has also been included to calculate this score). 
\%Imp denotes relative improvement in \textbf{AP} of the enhanced configuration over the corresponding semantic baseline within each regime.}
\label{tab:ir_metrics_templar_ratio07}
\end{table*}

Figure~\ref{fig:nlp_ir_lines} reveals consistent regime-specific trends on \textbf{TEMPLAR\_Bench (LogHub split)}. Detailed experiment results are provided in Tables~\ref{tab:nlp_metrics_templar} and~\ref{tab:ir_metrics_templar_ratio07}. For \textbf{NL queries}, \textbf{Nomic} achieves the highest absolute NLP scores (0.4615 baseline, 0.5002 reformulation), while \textbf{Gemma} leads in IR AP (0.4989 baseline, 0.5177 reformulation); in both cases, \textbf{Qwen} records the largest relative gains (+15.29\% NLP, +9.28\% IR). For \textbf{LL queries}, baselines are already strong (best: Nomic), but reranking substantially improves performance, with \textbf{Gemma}\footnote{Gemma performed best on internal logs, similar gains were observed} reaching the highest NLP Avg. (0.9746) and \textbf{Nomic} the strongest IR AP (0.9370), while \textbf{Qwen} again shows the largest relative improvements (+18.45\%, +18.81\%).

\subsection{Contrastive Training: Full Results and Analysis}
\label{apdx:contrastive_results}

\paragraph{TEMPLAR Automated IR results.}
Across all three query regimes on TEMPLAR, CL fine-tuning improves
every backbone on every metric. For LL queries, \textbf{Nomic}
achieves the strongest absolute CL performance (H@1 $= 0.992$,
MRR $= 0.995$, AP $= 0.995$), while \textbf{Gemma} records the
largest absolute gain ($\Delta$H@1 $= +0.184$). For NL queries,
where pretrained models score H@1 in the range $0.16$--$0.22$,
CL models improve to $0.40$--$0.49$, with \textbf{Gemma} reaching
the highest absolute CL H@1 ($0.489$) and \textbf{Qwen} showing the
largest relative gain ($\Delta$H@1 $= +0.254$). For reformulated
queries (RQ), gains are consistent across models
($\Delta$H@1 $= +0.19$--$+0.26$), with \textbf{Gemma} leading
absolute CL performance (H@1 $= 0.534$, MRR $= 0.638$).

\paragraph{Internal log Automated IR results.}
The gap between pretrained and CL performance is most pronounced on
internal production logs. Pretrained encoders score H@1 below $0.10$
on LL queries and below $0.03$ on NL queries, reflecting the domain
mismatch between general-purpose pretraining corpora and proprietary
log formats. After CL fine-tuning, H@1 reaches $0.40$--$0.47$ on
LL queries and $0.26$--$0.29$ on NL queries, with MRR gains of
$+0.35$--$+0.46$. Notably, \textbf{Nomic} achieves the highest CL
performance on LL queries (H@1 $= 0.475$, MRR $= 0.565$) while
\textbf{Gemma} leads on NL queries (H@1 $= 0.288$, MRR $= 0.381$).
These results validate that the LogHub-trained contrastive objective
transfers meaningfully to a distinct internal log distribution despite
the absence of internal data during training.

\begin{figure*}[htbp]
    \centering
    \includegraphics[width=0.92\textwidth]{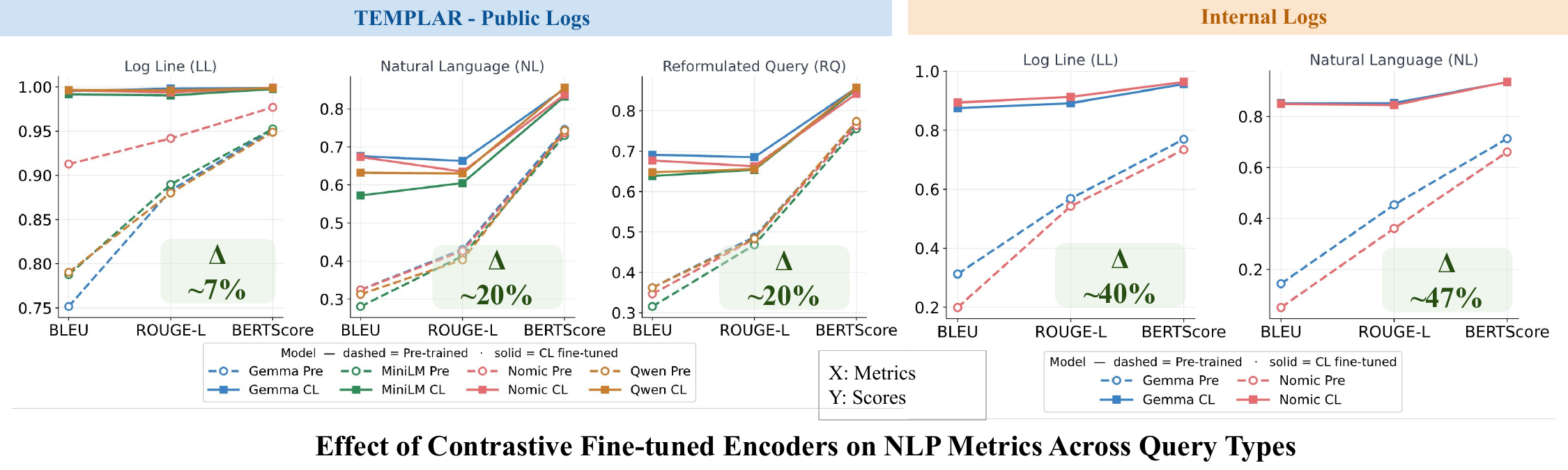}
    \caption{Automated NLP metric performance (BLEU, ROUGE-L, BERTScore-F1) of
    pretrained (\textbf{Pre}, dashed) vs.\ contrastively fine-tuned (\textbf{CL}, solid)
    embedding models across query types on \textbf{TEMPLAR} (three left panels) and
    \textbf{Internal Logs} (two right panels). CL models achieve near-perfect scores on
    LL queries and show the largest gains on NL queries; the narrowing gap at BERTScore
    indicates pretrained models retain partial semantic alignment but lack structural
    template precision.}
    \label{fig:nlp_results}
\end{figure*}

\paragraph{Automated NLP metric results.}
Table~\ref{tab:cl_nlp_results} and Figure~\ref{fig:nlp_results} report BLEU, ROUGE-L, and BERTScore-F1 across all settings. On
TEMPLAR LL queries, CL models achieve near-perfect scores across all
three metrics, with \textbf{Nomic} reaching BERTScore $= 0.999$ and
\textbf{Qwen} the highest CL BLEU ($0.996$). On NL queries,
\textbf{Gemma} leads in BLEU and ROUGE-L ($0.676$, $0.663$) while
\textbf{Qwen} achieves the highest BERTScore ($0.855$). On RQ
queries, \textbf{Gemma} leads in absolute CL BLEU ($0.691$) and
ROUGE-L ($0.685$), while \textbf{MiniLM} records the largest
$\Delta$BERTScore ($+0.098$). On Internal Logs, gains are significant:
BLEU improves from $0.10$--$0.31$ (pretrained) to $0.85$--$0.89$
(CL) on LL queries, and from $0.05$--$0.14$ to $0.85$ on NL queries,
with \textbf{Nomic} achieving the largest $\Delta$BLEU on both
($+0.695$ LL, $+0.799$ NL).

\begin{table*}[htbp]
\centering
\small
\setlength{\tabcolsep}{3pt}
\renewcommand{\arraystretch}{1.10}

\begin{tabular}{@{}ll*{9}{c}@{}}
\toprule
\textbf{Query} &
\textbf{Model} &
\multicolumn{3}{c}{\textbf{BLEU}} &
\multicolumn{3}{c}{\textbf{ROUGE-L}} &
\multicolumn{3}{c}{\textbf{BERTScore-F1}} \\
\cmidrule(lr){3-5}
\cmidrule(lr){6-8}
\cmidrule(lr){9-11}
& &
\textbf{Pre} & \textbf{CL} & \textbf{$\Delta$} &
\textbf{Pre} & \textbf{CL} & \textbf{$\Delta$} &
\textbf{Pre} & \textbf{CL} & \textbf{$\Delta$} \\

\midrule
\multicolumn{11}{l}{
\textbf{TEMPLAR}
\textit{(23,343-template corpus; 626 benchmark pairs)}
} \\
\midrule

\textbf{LL}
& Gemma
& 0.7516 & 0.9953 & \textbf{+0.244}
& 0.8831 & \textbf{0.9981} & +0.115
& 0.9512 & 0.9989 & +0.048 \\

& MiniLM
& 0.7875 & 0.9917 & +0.204
& 0.8897 & 0.9903 & +0.101
& 0.9525 & 0.9976 & +0.045 \\

& Nomic
& \textbf{0.9127} & 0.9961 & +0.083
& \textbf{0.9418} & 0.9936 & +0.052
& \textbf{0.9769} & \textbf{0.9991} & +0.022 \\

& Qwen
& 0.7903 & \textbf{0.9964} & +0.206
& 0.8800 & 0.9961 & \textbf{+0.116}
& 0.9488 & 0.9985 & \textbf{+0.050} \\

\addlinespace[3pt]

\textbf{NL}
& Gemma
& \textbf{0.3247} & \textbf{0.6756} & \textbf{+0.351}
& \textbf{0.4306} & \textbf{0.6630} & \textbf{+0.232}
& \textbf{0.7456} & 0.8525 & +0.107 \\

& MiniLM
& 0.2806 & 0.5722 & +0.292
& 0.4135 & 0.6049 & +0.191
& 0.7297 & 0.8323 & +0.103 \\

& Nomic
& 0.3242 & 0.6735 & +0.349
& 0.4263 & 0.6347 & +0.208
& 0.7365 & 0.8366 & +0.100 \\

& Qwen
& 0.3127 & 0.6322 & +0.320
& 0.4032 & 0.6300 & +0.227
& 0.7429 & \textbf{0.8553} & \textbf{+0.112} \\

\addlinespace[3pt]

\textbf{RQ}
& Gemma
& \textbf{0.3623} & \textbf{0.6910} & +0.329
& \textbf{0.4876} & \textbf{0.6850} & \textbf{+0.197}
& 0.7703 & 0.8567 & +0.086 \\

& MiniLM
& 0.3154 & 0.6385 & +0.323
& 0.4681 & 0.6538 & +0.186
& 0.7555 & 0.8533 & \textbf{+0.098} \\

& Nomic
& 0.3465 & 0.6770 & \textbf{+0.331}
& 0.4830 & 0.6626 & +0.180
& 0.7636 & 0.8419 & +0.078 \\

& Qwen
& 0.3621 & 0.6477 & +0.286
& 0.4834 & 0.6556 & +0.172
& \textbf{0.7736} & \textbf{0.8571} & +0.084 \\

\midrule
\multicolumn{11}{l}{
\textbf{Internal Logs}
\textit{($\sim$25k templates indexed; $\sim$2.5k benchmark pairs)}
} \\
\midrule

\textbf{LL}
& Gemma
& \textbf{0.3126} & 0.8748 & +0.562
& \textbf{0.5681} & 0.8917 & +0.324
& \textbf{0.7694} & 0.9563 & +0.187 \\

& Nomic
& 0.1992 & \textbf{0.8938} & \textbf{+0.695}
& 0.5422 & \textbf{0.9129} & \textbf{+0.371}
& 0.7340 & \textbf{0.9637} & \textbf{+0.230} \\

\addlinespace[3pt]

\textbf{NL}
& Gemma
& \textbf{0.1440} & \textbf{0.8522} & +0.708
& \textbf{0.4535} & \textbf{0.8526} & +0.399
& \textbf{0.7133} & 0.9350 & +0.222 \\

& Nomic
& 0.0507 & 0.8496 & \textbf{+0.799}
& 0.3607 & 0.8452 & \textbf{+0.485}
& 0.6610 & \textbf{0.9358} & \textbf{+0.275} \\

\bottomrule
\end{tabular}

\caption{Automated NLP metric performance of pretrained (\textbf{Pre}) versus
contrastively fine-tuned (\textbf{CL}) embedding models across query types: log-line
(\textbf{LL}), natural language (\textbf{NL}), and reformulated query (\textbf{RQ}).
Metrics are BLEU, ROUGE-L, and BERTScore-F1; higher is better for all.
$\Delta$ denotes the absolute gain of CL over Pre.
\textbf{TEMPLAR} uses the full 23,343-template corpus with 626 benchmark pairs.
\textbf{Internal Logs} indexes $\sim$25k production templates against $\sim$2.5k
engineer-annotated pairs.
Within each query-type block, \textbf{bold} denotes the best Pre, CL, and $\Delta$
value per column.
CL models are fine-tuned with the InfoNCE objective in Section 4.2 in the paper.} 
\label{tab:cl_nlp_results}
\end{table*}

\section{Additional Results \& Tables}
\label{apdx:add_res}
Table~\ref{tab:ir_metrics_templar_ratio08} confirms that the overall trends persist under a stricter IR match ratio of $0.8$, with reformulation improving NL retrieval and BM25 reranking yielding substantial gains for LL queries, while \textbf{Gemma} and \textbf{Nomic} remain strongest in absolute AP. Table~\ref{tab:ir_metrics_pgv_ratio07_08} further shows that these improvements are robust to a VectorDB swap (FAISS to PostgreSQL + PGVector). The ablation results in Table~\ref{tab:ablation_gemma} highlight that query reformulation provides consistent gains over the semantic baseline, whereas introducing a cross-encoder (Zeranker2) substantially degrades both NLP and IR performance, underscoring the importance of lightweight lexical reranking over small cross-encoders not adapted to log data.

\paragraph{TEMPLAR Hard (RCAEval Extension).}
Tables~\ref{tab:nlp_metrics_templar_hard} and~\ref{tab:ir_metrics_templar_hard_faiss}
report results on the TEMPLAR Hard split derived from RCAEval. Long,
structurally variable templates with repetitive OOV tokens make LSU
extraction difficult, limiting query reformulation gains for NL
queries (AP largely comparable to baseline, though P@1 improves via
better lexical anchoring). BM25 reranking consistently outperforms
semantic retrieval for LL queries, underscoring the importance of
exact token matching in highly variable log environments.

\begin{table*}[htbp]
\centering
\small
\setlength{\tabcolsep}{2.8pt}
\renewcommand{\arraystretch}{1.06}

\begin{tabular}{@{}lccccccccccc@{}}
\toprule
\textbf{Setup \& Model}
& \textbf{P@1} & \textbf{R@1} & \textbf{N@1} & \textbf{Hit@1}
& \textbf{P@5} & \textbf{R@5} & \textbf{N@5} & \textbf{Hit@5}
& \textbf{MRR} & \textbf{AP} & \textbf{\%Imp} \\
\midrule

\multicolumn{12}{c}{\textbf{Natural Language Queries}} \\
\midrule
\multicolumn{12}{l}{\textbf{Baseline (semantic retrieval)}} \\
\midrule

\textbf{MiniLM} & 0.2972 & 0.1570 & 0.2972 & 0.2972
& 0.2088 & 0.5099 & 0.4085 & 0.6297
& 0.4200 & 0.3928 & -- \\

\textbf{Gemma} & 0.2932 & 0.1657 & 0.2932 & 0.2932
& 0.2344 & 0.6125 & 0.4675 & 0.7469
& 0.4615 & \best{0.4418} & -- \\

\textbf{Nomic} & 0.3200 & 0.1761 & 0.3200 & 0.3200
& 0.2228 & 0.5432 & 0.4406 & 0.6690
& 0.4498 & \second{0.4233} & -- \\

\textbf{Qwen} & 0.2091 & 0.1247 & 0.2091 & 0.2091
& 0.1730 & 0.4564 & 0.3496 & 0.5503
& 0.3362 & 0.3418 & -- \\

\midrule
\multicolumn{12}{l}{\textbf{Query Reformulation}} \\
\midrule

\textbf{MiniLM} & 0.3420 & 0.1882 & 0.3420 & 0.3420
& 0.2209 & 0.5328 & 0.4430 & 0.6604
& 0.4603 & 0.4296 & \second{9.3497} \\

\textbf{Gemma} & 0.3695 & 0.2154 & 0.3695 & 0.3695
& 0.2459 & 0.6247 & 0.5017 & 0.7626
& 0.5100 & \best{0.4744} & 7.3731 \\

\textbf{Nomic} & 0.3876 & 0.2159 & 0.3876 & 0.3876
& 0.2360 & 0.5578 & 0.4764 & 0.6887
& 0.4994 & \second{0.4602} & 8.7141 \\

\textbf{Qwen} & 0.2752 & 0.1746 & 0.2752 & 0.2752
& 0.1899 & 0.5103 & 0.4070 & 0.5983
& 0.3947 & 0.3894 & \best{13.9321} \\

\midrule
\multicolumn{12}{c}{\textbf{Log Line Queries}} \\
\midrule
\multicolumn{12}{l}{\textbf{Baseline (semantic retrieval)}} \\
\midrule

\textbf{MiniLM} & 0.8443 & 0.5493 & 0.8443 & 0.8443
& 0.3349 & 0.8015 & 0.8099 & 0.9450
& 0.8879 & 0.7985 & -- \\

\textbf{Gemma} & 0.8404 & 0.5547 & 0.8404 & 0.8404
& 0.3385 & 0.8240 & 0.8222 & 0.9654
& 0.8892 & \second{0.8087} & -- \\

\textbf{Nomic} & 0.9363 & 0.6097 & 0.9363 & 0.9363
& 0.3634 & 0.8414 & 0.8729 & 0.9796
& 0.9549 & \best{0.8661} & -- \\

\textbf{Qwen} & 0.8019 & 0.5636 & 0.8019 & 0.8019
& 0.2948 & 0.7712 & 0.7789 & 0.8907
& 0.8362 & 0.7709 & -- \\

\midrule
\multicolumn{12}{l}{\textbf{BM25 Reranker}} \\
\midrule

\textbf{MiniLM} & 0.9568 & 0.6308 & 0.9568 & 0.9568
& 0.4057 & 0.9114 & 0.9396 & 0.9662
& 0.9615 & 0.9333 & 16.8768 \\

\textbf{Gemma} & 0.9819 & 0.6562 & 0.9819 & 0.9819
& 0.4063 & 0.9279 & 0.9577 & 0.9937
& 0.9865 & \second{0.9516} & \best{17.6650} \\

\textbf{Nomic} & 0.9796 & 0.6411 & 0.9796 & 0.9796
& 0.4222 & 0.9225 & 0.9587 & 0.9898
& 0.9843 & \best{0.9525} & 9.9697 \\

\textbf{Qwen} & 0.9253 & 0.6552 & 0.9253 & 0.9253
& 0.3533 & 0.8880 & 0.9105 & 0.9332
& 0.9287 & 0.9065 & \second{17.5918} \\

\bottomrule
\end{tabular}

\caption{
Automated IR metrics on \textbf{TEMPLAR\_Bench (LogHub split)} using \textbf{FAISS} with \textbf{IR Match Ratio = 0.8}, \textbf{Retrieved candidates = 20}. 
We report Precision@k (P@k), Recall@k (R@k), NDCG@k (N@k), and Hit@k at $k\in\{1,5\}$, along with MRR and Average Precision (AP)(@3 results has also been included to calculate this score). 
\%Imp denotes relative improvement in \textbf{AP} of the enhanced configuration over the corresponding semantic baseline within each regime.}
\label{tab:ir_metrics_templar_ratio08}
\end{table*}

\begin{table*}[htbp]
\centering
\small
\setlength{\tabcolsep}{2.8pt}
\renewcommand{\arraystretch}{1.06}

\begin{tabular}{@{}lccccccccccc@{}}
\toprule
\textbf{Setup \& Model}
& \textbf{P@1} & \textbf{R@1} & \textbf{N@1} & \textbf{Hit@1}
& \textbf{P@5} & \textbf{R@5} & \textbf{N@5} & \textbf{Hit@5}
& \textbf{MRR} & \textbf{AP} & \textbf{\%Imp} \\
\midrule

\multicolumn{12}{c}{\textbf{IR Match Ratio = 0.7}} \\
\midrule

\multicolumn{12}{c}{\textbf{Natural Language Queries}} \\
\midrule
\multicolumn{12}{l}{\textbf{Baseline (semantic retrieval)}} \\
\midrule

\textbf{Gemma}
& 0.3624 & 0.1503 & 0.3624 & 0.3624
& 0.3208 & 0.5771 & 0.5021 & 0.7846
& 0.5379 & \best{0.4926} & -- \\

\textbf{Nomic}
& 0.4033 & 0.1528 & 0.4033 & 0.4033
& 0.3050 & 0.5103 & 0.4692 & 0.7020
& 0.5307 & 0.4645 & -- \\

\midrule
\multicolumn{12}{l}{\textbf{Query Reformulation}} \\
\midrule

\textbf{Gemma}
& 0.4332 & 0.1804 & 0.4332 & 0.4332
& 0.3280 & 0.5770 & 0.5222 & 0.7877
& 0.5754 & \best{0.5105} & 3.6233 \\

\textbf{Nomic}
& 0.4528 & 0.1748 & 0.4528 & 0.4528
& 0.3149 & 0.5136 & 0.4912 & 0.7115
& 0.5635 & 0.4857 & \best{4.5554} \\

\midrule
\multicolumn{12}{c}{\textbf{Log Line Queries}} \\
\midrule
\multicolumn{12}{l}{\textbf{Baseline (semantic retrieval)}} \\
\midrule

\textbf{Gemma}
& 0.8640 & 0.4360 & 0.8640 & 0.8640
& 0.4346 & 0.7473 & 0.8012 & 0.9693
& 0.9072 & 0.7916 & -- \\

\textbf{Nomic}
& 0.9324 & 0.4594 & 0.9324 & 0.9324
& 0.4539 & 0.7455 & 0.8287 & 0.9631
& 0.9469 & \best{0.8242} & -- \\

\midrule
\multicolumn{12}{l}{\textbf{BM25 Reranker}} \\
\midrule

\textbf{Gemma}
& 0.9764 & 0.4941 & 0.9764 & 0.9764
& 0.5178 & 0.8540 & 0.9280 & 0.9851
& 0.9797 & \best{0.9236} & \best{16.6846} \\

\textbf{Nomic}
& 0.9623 & 0.4784 & 0.9623 & 0.9623
& 0.5322 & 0.8370 & 0.9210 & 0.9709
& 0.9664 & 0.9163 & 11.1706 \\

\specialrule{1.2pt}{0.6ex}{0.6ex}

\multicolumn{12}{c}{\textbf{IR Match Ratio = 0.8}} \\
\midrule

\multicolumn{12}{c}{\textbf{Natural Language Queries}} \\
\midrule
\multicolumn{12}{l}{\textbf{Baseline (semantic retrieval)}} \\
\midrule

\textbf{Gemma}
& 0.2885 & 0.1629 & 0.2885 & 0.2885
& 0.2313 & 0.6019 & 0.4605 & 0.7358
& 0.4733 & \best{0.4352} & -- \\

\textbf{Nomic}
& 0.3145 & 0.1727 & 0.3145 & 0.3145
& 0.2192 & 0.5327 & 0.4328 & 0.6557
& 0.4596 & 0.4159 & -- \\

\midrule
\multicolumn{12}{l}{\textbf{Query Reformulation}} \\
\midrule

\textbf{Gemma}
& 0.3648 & 0.2117 & 0.3648 & 0.3648
& 0.2426 & 0.6127 & 0.4935 & 0.7500
& 0.5173 & \best{0.4674} & 7.3852 \\

\textbf{Nomic}
& 0.3774 & 0.2102 & 0.3774 & 0.3774
& 0.2292 & 0.5415 & 0.4635 & 0.6690
& 0.5009 & 0.4481 & \best{7.7412} \\

\midrule
\multicolumn{12}{c}{\textbf{Log Line Queries}} \\
\midrule
\multicolumn{12}{l}{\textbf{Baseline (semantic retrieval)}} \\
\midrule

\textbf{Gemma}
& 0.8381 & 0.5544 & 0.8381 & 0.8381
& 0.3354 & 0.8171 & 0.8172 & 0.9568
& 0.8871 & 0.8042 & -- \\

\textbf{Nomic}
& 0.9230 & 0.5997 & 0.9230 & 0.9230
& 0.3572 & 0.8255 & 0.8583 & 0.9615
& 0.9411 & \best{0.8519} & -- \\

\midrule
\multicolumn{12}{l}{\textbf{BM25 Reranker}} \\
\midrule

\textbf{Gemma}
& 0.9741 & 0.6520 & 0.9741 & 0.9741
& 0.4024 & 0.9178 & 0.9489 & 0.9835
& 0.9778 & \best{0.9434} & \best{17.3119} \\

\textbf{Nomic}
& 0.9591 & 0.6272 & 0.9591 & 0.9591
& 0.4143 & 0.9038 & 0.9392 & 0.9709
& 0.9648 & 0.9327 & 9.4819 \\

\bottomrule
\end{tabular}

\caption{
Automated IR metrics on \textbf{TEMPLAR\_Bench (LogHub split)} using \textbf{PostgreSQLv17 + PGVector} with retrieved candidates $=20$.
We report Precision@k (P@k), Recall@k (R@k), NDCG@k (N@k), and Hit@k at $k\in\{1,5\}$, along with MRR and Average Precision (AP).
\%Imp denotes relative improvement in \textbf{AP} of the enhanced configuration over the corresponding semantic baseline within each regime.}
\label{tab:ir_metrics_pgv_ratio07_08}
\end{table*}

\begin{table*}[htbp]
\centering
\small
\setlength{\tabcolsep}{4pt}
\renewcommand{\arraystretch}{1.08}

\begin{tabular}{@{}lccccccc@{}}
\toprule
\textbf{Setup \& Model}
& \textbf{BLEU} & \textbf{R1} & \textbf{R2} & \textbf{RL}
& \textbf{BS} & \textbf{Avg.} & \textbf{\%Imp} \\
\midrule

\multicolumn{8}{c}{\textbf{Natural Language Queries}} \\
\midrule
\multicolumn{8}{l}{\textbf{Baseline (semantic retrieval)}} \\
\midrule

\textbf{Gemma}
& 0.0000 & 0.5245 & 0.4190 & 0.5233
& 0.7796 & \best{0.4493} & -- \\

\textbf{Nomic}
& 0.0000 & 0.4731 & 0.3658 & 0.4716
& 0.7550 & 0.4131 & -- \\

\midrule
\multicolumn{8}{l}{\textbf{Query Reformulation}} \\
\midrule

\textbf{Gemma}
& 0.0000 & 0.5409 & 0.4399 & 0.5402
& 0.7916 & \best{0.4625} & \best{2.9471} \\

\textbf{Nomic}
& 0.0000 & 0.4741 & 0.3715 & 0.4734
& 0.7496 & 0.4137 & 0.1515 \\

\midrule
\multicolumn{8}{c}{\textbf{Log Line Queries}} \\
\midrule
\multicolumn{8}{l}{\textbf{Baseline (semantic retrieval)}} \\
\midrule

\textbf{Gemma}
& 0.3119 & 0.8403 & 0.7865 & 0.8399
& 0.9773 & \best{0.7512} & -- \\

\textbf{Nomic}
& 0.2678 & 0.7762 & 0.7010 & 0.7755
& 0.9328 & 0.6906 & -- \\

\midrule
\multicolumn{8}{l}{\textbf{BM25 Reranker}} \\
\midrule

\textbf{Gemma}
& 0.6213 & 0.9103 & 0.8783 & 0.9095
& 0.9859 & \best{0.8610} & \best{14.6237} \\

\textbf{Nomic}
& 0.4240 & 0.7955 & 0.7188 & 0.7942
& 0.9275 & 0.7320 & 5.9929 \\

\bottomrule
\end{tabular}

\caption{
Automated NLP metrics for template retrieval on \textbf{TEMPLAR\_Bench\_Hard} (RCAEval-derived) under two query regimes using \textbf{FAISS}.
Gemma = google/embeddinggemma-300m; Nomic = nomic-ai/nomic-embed-text-v1.5.
BS denotes BERTScore-F1.
Avg.\ is the arithmetic mean of BLEU, ROUGE-1/2/L, and BS.
\%Imp denotes relative improvement in Avg.\ of Query Reformulation or BM25 re-ranking over the corresponding semantic baseline.}
\label{tab:nlp_metrics_templar_hard}
\end{table*}

\begin{table*}[htbp]
\centering
\small
\setlength{\tabcolsep}{2.8pt}
\renewcommand{\arraystretch}{1.06}

\begin{tabular}{@{}lccccccccccc@{}}
\toprule
\textbf{Setup \& Model}
& \textbf{P@1} & \textbf{R@1} & \textbf{N@1} & \textbf{Hit@1}
& \textbf{P@5} & \textbf{R@5} & \textbf{N@5} & \textbf{Hit@5}
& \textbf{MRR} & \textbf{AP} & \textbf{\%Imp} \\
\midrule

\multicolumn{12}{c}{\textbf{IR Match Ratio = 0.7}} \\
\midrule

\multicolumn{12}{c}{\textbf{Natural Language Queries}} \\
\midrule
\multicolumn{12}{l}{\textbf{Baseline (semantic retrieval)}} \\
\midrule
\textbf{Gemma}
& 0.3700 & 0.0630 & 0.3700 & 0.3700
& 0.3900 & 0.3174 & 0.4369 & 0.6900
& 0.4720 & \best{0.4743} & -- \\

\textbf{Nomic}
& 0.3000 & 0.0387 & 0.3000 & 0.3000
& 0.3300 & 0.2318 & 0.3443 & 0.6900
& 0.4670 & 0.3861 & -- \\

\midrule
\multicolumn{12}{l}{\textbf{Query Reformulation}} \\
\midrule
\textbf{Gemma}
& 0.3900 & 0.0653 & 0.3900 & 0.3900
& 0.3860 & 0.3194 & 0.4410 & 0.6800
& 0.4828 & \best{0.4692} & -1.06 \\

\textbf{Nomic}
& 0.2600 & 0.0356 & 0.2600 & 0.2600
& 0.3220 & 0.2428 & 0.3375 & 0.7000
& 0.4368 & 0.3804 & -1.48 \\

\midrule
\multicolumn{12}{c}{\textbf{Log Line Queries}} \\
\midrule
\multicolumn{12}{l}{\textbf{Baseline (semantic retrieval)}} \\
\midrule
\textbf{Gemma}
& 0.9700 & 0.1975 & 0.9700 & 0.9700
& 0.8100 & 0.4421 & 0.9413 & 0.9900
& 0.9800 & \best{0.9362} & -- \\

\textbf{Nomic}
& 0.7900 & 0.2397 & 0.7900 & 0.7900
& 0.6620 & 0.4250 & 0.8083 & 0.9800
& 0.8850 & 0.8707 & -- \\

\midrule
\multicolumn{12}{l}{\textbf{BM25 Reranker}} \\
\midrule
\textbf{Gemma}
& 1.0000 & 0.2091 & 1.0000 & 1.0000
& 0.8460 & 0.4866 & 0.9970 & 1.0000
& 1.0000 & \best{0.9941} & \best{6.18} \\

\textbf{Nomic}
& 0.6600 & 0.2324 & 0.6600 & 0.6600
& 0.7140 & 0.4657 & 0.8399 & 0.9900
& 0.8250 & 0.9042 & 3.85 \\

\specialrule{1.2pt}{0.6ex}{0.6ex}

\multicolumn{12}{c}{\textbf{IR Match Ratio = 0.8}} \\
\midrule

\multicolumn{12}{c}{\textbf{Natural Language Queries}} \\
\midrule
\multicolumn{12}{l}{\textbf{Baseline (semantic retrieval)}} \\
\midrule
\textbf{Gemma}
& 0.3300 & 0.0679 & 0.3300 & 0.3300
& 0.3480 & 0.3084 & 0.4015 & 0.6600
& 0.4390 & \best{0.4420} & -- \\

\textbf{Nomic}
& 0.2700 & 0.0465 & 0.2700 & 0.2700
& 0.2980 & 0.2384 & 0.3245 & 0.6800
& 0.4415 & 0.3679 & -- \\

\midrule
\multicolumn{12}{l}{\textbf{Query Reformulation}} \\
\midrule
\textbf{Gemma}
& 0.3400 & 0.0692 & 0.3400 & 0.3400
& 0.3480 & 0.3206 & 0.4107 & 0.6600
& 0.4473 & \best{0.4394} & -0.58 \\

\textbf{Nomic}
& 0.2500 & 0.0460 & 0.2500 & 0.2500
& 0.2900 & 0.2486 & 0.3211 & 0.6900
& 0.4268 & 0.3654 & -0.70 \\

\midrule
\multicolumn{12}{c}{\textbf{Log Line Queries}} \\
\midrule
\multicolumn{12}{l}{\textbf{Baseline (semantic retrieval)}} \\
\midrule
\textbf{Gemma}
& 0.9500 & 0.2194 & 0.9500 & 0.9500
& 0.7640 & 0.4494 & 0.9200 & 0.9700
& 0.9583 & \best{0.9187} & -- \\

\textbf{Nomic}
& 0.7300 & 0.2556 & 0.7300 & 0.7300
& 0.6120 & 0.4343 & 0.7739 & 0.9500
& 0.8337 & 0.8392 & -- \\

\midrule
\multicolumn{12}{l}{\textbf{BM25 Reranker}} \\
\midrule
\textbf{Gemma}
& 0.9700 & 0.2218 & 0.9700 & 0.9700
& 0.8060 & 0.4957 & 0.9697 & 0.9800
& 0.9750 & \best{0.9655} & 5.09 \\

\textbf{Nomic}
& 0.6400 & 0.2598 & 0.6400 & 0.6400
& 0.6600 & 0.4847 & 0.8130 & 0.9800
& 0.8067 & 0.8820 & \best{5.11} \\

\bottomrule
\end{tabular}

\caption{
Automated IR metrics on \textbf{TEMPLAR\_Bench\_Hard (RCAEval-derived split)} using \textbf{FAISS} with retrieved candidates $=20$.
We report Precision@k (P@k), Recall@k (R@k), NDCG@k (N@k), and Hit@k at $k\in\{1,5\}$, along with MRR and Average Precision (AP).
\%Imp denotes relative improvement in \textbf{AP} of the enhanced configuration over the corresponding semantic baseline within each regime.}
\label{tab:ir_metrics_templar_hard_faiss}
\end{table*}

\section{Deployment and Industrial Impact}
\label{apdx:deployment}

\subsection{Operational Context}
\label{apdx:deployment_context}

ATLAS is deployed to support quality assurance triage across complex
software suites spanning hardware, hypervisors, and hybrid cloud
environments. At this scale, the test infrastructure executes
approximately 30K tests weekly at hourly and daily cadences,
generating failure payloads of 2--20\,GB (peak bundle sizes can exceed 100GB) per bundle at a
30--40\% failure rate. Prior to ATLAS, manual triage of these
failures required up to two weeks per cycle, an unsustainable
bottleneck for continuous product delivery. The core challenge is
not storage but \emph{findability}: without targeted log search,
Engineers cannot efficiently isolate the failure-originating
component or service across heterogeneous distributed logs that
lack uniform observability instrumentation (e.g., OpenTelemetry).
ATLAS addresses this by indexing stable template abstractions
rather than raw log lines, making the search corpus robust to log
volume fluctuations and version drift without requiring changes
to upstream logging infrastructure.

\subsection{System Architecture in Production}
\label{apdx:deployment_architecture}

ATLAS runs as a containerized microservice with two production APIs
operating in tandem.

\paragraph{Ingestion Pipeline.}
An unattended Apache Spark-based ingestion pipeline processes raw
log bundles asynchronously. For each bundle, the pipeline filters
irrelevant records, parses raw lines into canonical templates via
Drain3, deduplicates against the existing index and embeds
templates with associated metadata before writing to a
PostgreSQL-backed vector store with PGVector. The ingestion API
leverages an in-memory job queue with persistent state, enabling
fault-tolerant recovery without data loss across bundle sizes
exceeding 100\,GB at peak.

\paragraph{Search API.}
The Search API exposes keyword, semantic, and hybrid retrieval
modes, returning ranked template matches with provenance metadata
including source system, event identifier, and occurrence
statistics. Its modular agent-based design allows plug-and-play
substitution of embedding models and retrieval strategies without
pipeline restarts to support iterative RCA workflows.

\paragraph{Self-improvement.}
ATLAS monitors retrieval quality through engineer feedback and
automated relevance signals, using low-confidence or dismissed
results to trigger targeted re-indexing and reranking weight
updates. This closed-loop mechanism ensures the system adapts to
log evolution and vocabulary drift over time without requiring
manual intervention.

\subsection{Operational Statistics}
\label{apdx:deployment_stats}

Table~\ref{tab:deployment_stats} summarizes key operational metrics
collected from the live production system. Search latency remains
under one second across all query types, supporting the interactive
RCA loop described in Section 7 in the paper. 
Ingestion throughput
of 20\,GB/hour accommodates the typical 2--20\,GB bundle sizes
encountered in daily QA runs, with the system sustaining peak
bundles exceeding 100\,GB via the asynchronous job queue. The
10\% average failure rate in weekly QA tests (rising to 30--40\%
under active fault injection) reflects the genuine difficulty of
the triage problem ATLAS is designed to accelerate.


\begin{table}[htbp]
\centering
\small
\setlength{\tabcolsep}{5pt}
\renewcommand{\arraystretch}{1.10}

\begin{tabular}{@{}lr@{}}
\toprule
\textbf{Metric} & \textbf{Value} \\
\midrule
Avg.\ Search API latency     & 0.68\,s \\
Ingestion throughput         & 20\,GB/hour \\
Typical bundle size (QA)     & 2--20\,GB \\
Peak bundle size             & $>$100\,GB \\
Template processing time     & 0.003--0.145\,s \\
Embedding time per template  & 0.001--0.24\,s \\
Weekly QA tests executed     & ${\sim}$30K \\
Avg.\ failure rate           & 10\% (${\uparrow}$30--40\% peak) \\
\bottomrule
\end{tabular}

\caption{Operational statistics from the ATLAS production
deployment. Latency and throughput figures are averages over
weekly QA test cycles.}
\label{tab:deployment_stats}
\end{table}

\subsection{Practical Impact}
\label{apdx:deployment_impact}
The primary productivity gain from ATLAS is the reduction of
engineer triage cycle time from approximately two weeks to two to
three days. This is achieved by replacing the iterative manual
grep-driven log inspection, which requires exact or near-exact
keyword matches and domain expertise for each unfamiliar service, with targeted template-level semantic search that generalizes across lexical variation and log evolution. In practice, engineers begin from a symptomatic failure, issue one or more log-line or natural-language queries to ATLAS, and iteratively narrow the failure origin to a specific service or component. Each query returns in under one second, making the RCA loop genuinely interactive.

\subsection{Engineer Satisfaction}
\label{apdx:engineer_satisfaction}

Qualitative feedback on ATLAS was collected from the QA and
reliability engineering team using a five-point Likert scale
(1: very dissatisfied, 5: very satisfied) across seven operational
criteria. Table~\ref{tab:engineer_satisfaction} reports the
collected scores. Search relevance for natural language queries
(3.5) reflects the known difficulty of NL-to-template retrieval
for compact models, and directly motivates the contrastive
fine-tuning 
, where CL
models substantially close this gap. Scores for log-line search
relevance (4.0), response time (4.0), and workflow integration
(4.0) confirm that ATLAS meets the latency and usability
requirements of production RCA workflows.


\begin{table}[htbp]
\centering
\small
\setlength{\tabcolsep}{5pt}
\renewcommand{\arraystretch}{1.10}

\begin{tabular}{@{}lc@{}}
\toprule
\textbf{Criterion} & \textbf{Score (1--5)} \\
\midrule
Ease of use                          & 4.2 \\
Search relevance --- NL queries      & 3.5 \\
Search relevance --- LL queries      & 4.0 \\
Response time                        & 4.0 \\
Interpretability of results          & 3.9 \\
Integration with existing workflow   & 4.0 \\
Overall satisfaction                 & 3.9 \\
\bottomrule
\end{tabular}

\caption{Engineer satisfaction scores for ATLAS collected
on a five-point Likert scale (1: very dissatisfied, 5: very
satisfied) across seven operational criteria. Scores reflect
feedback from the QA and reliability engineering team following
deployment.}
\label{tab:engineer_satisfaction}
\end{table}














\begin{table}[htbp]
\centering
\scriptsize
\setlength{\tabcolsep}{6pt}
\renewcommand{\arraystretch}{1.08}

\begin{tabular}{@{}lcccc@{}}
\toprule
\textbf{Setup (Gemma)}
& \textbf{NLP\_avg}
& \textbf{IR\_AP}
& \textbf{P@1}
& \textbf{P@5} \\
\midrule

\multicolumn{5}{l}{\textbf{Natural Language Queries}} \\
\midrule

\textbf{Reformulated Query (RQ)} 
& 0.4987 & 0.4744 & 0.3695 & 0.2459 \\

\textbf{RQ + BM25 Reranker} 
& 0.4183 & 0.4081 & 0.3192 & 0.2404 \\

\textbf{RQ + Zeranker2 (Cross-Encoder)} 
& 0.2400 & 0.1967 & 0.0802 & 0.1033 \\

\textbf{Baseline (semantic)} 
& 0.4544 & 0.4418 & 0.2932 & 0.2344 \\

\midrule
\multicolumn{5}{l}{\textbf{Log Line Queries}} \\
\midrule

\textbf{BM25 Reranker} 
& 0.9746 & 0.9516 & 0.9819 & 0.4063 \\

\textbf{BM25 + Zeranker2 (Cross-Encoder)} 
& 0.2647 & 0.2787 & 0.1430 & 0.1676 \\

\textbf{Baseline (semantic)} 
& 0.8228 & 0.8087 & 0.8404 & 0.3385 \\

\bottomrule
\end{tabular}

\caption{
Ablation study on \textbf{Gemma} evaluating the effect of query reformulation and cross-encoder reranking. We report NLP\_avg (mean of BLEU, ROUGE-1/2/L, and BERTScore-F1), IR Average Precision (IR\_AP), and Precision at $k \in \{1,5\}$ for IR Match Ratio = 0.7.}
\label{tab:ablation_gemma}
\end{table}

\end{document}